\documentclass{wam}
\usepackage{amsmath,amssymb,wrapfig}
\hypersetup{pdftitle={VibeArena: Self-Evolving Executable Worlds for Embodied Agents},pdfauthor={Dongli Wu, Hongye Hou, Yi RONG, Tongyan Hua, Jing OU, Zhuoxiao Li, Shuai Zhang, Fangneng Zhan, Wufan Zhao}}
\usepackage{listings}
\definecolor{promptInk}{HTML}{101B2A}
\definecolor{promptTag}{HTML}{214F86}
\definecolor{promptFill}{HTML}{F3F6FA}
\lstdefinestyle{irprompt}{
  basicstyle=\ttfamily\fontsize{9.2}{11.25}\selectfont\color{promptInk},
  columns=fullflexible,keepspaces=true,showstringspaces=false,
  numbers=none,frame=none,breaklines=true,breakatwhitespace=true,
  breakindent=1.5em,aboveskip=2.5pt,belowskip=0pt
}
\newsavebox{\promptbody}
\newenvironment{promptblock}[2]{%
  \par\noindent\begin{minipage}{\linewidth}%
  \setlength{\fboxsep}{9pt}%
  \begin{lrbox}{\promptbody}\begin{minipage}{\dimexpr\linewidth-2\fboxsep\relax}%
  \setlength{\parindent}{0pt}\setlength{\parskip}{4pt}%
  {\color{promptInk}\bfseries\strut #1\hfill{\small\color{promptTag}#2}\par}%
  {\color{promptTag!35}\hrule height 0.5pt}%
}{%
  \end{minipage}\end{lrbox}%
  \colorbox{promptFill}{\usebox{\promptbody}}%
  \end{minipage}\par
}
\newcommand{\promptrole}[1]{\par{\small\bfseries\color{promptTag}#1}\enspace\ignorespaces}
\newcommand{\examplebox}[1]{%
  \par\smallskip\noindent\begingroup
  \setlength{\fboxsep}{5pt}%
  \colorbox{black!3}{\parbox{\dimexpr\linewidth-2\fboxsep\relax}{\small\raggedright #1}}%
  \endgroup\par\smallskip
}
\definecolor{rankFirst}{HTML}{B7DFC1}
\definecolor{rankSecond}{HTML}{D3EBD8}
\definecolor{rankThird}{HTML}{EDF5EF}
\newcommand{\rankcell}[2]{\begingroup\setlength{\fboxsep}{0.5pt}\colorbox{#1}{\makebox[32pt][r]{\strut #2}}\endgroup}

\title{VibeArena: Self-Evolving Executable Worlds\\for Embodied Agents}
\author[1]{Dongli Wu}
\author[1]{Hongye Hou}
\author[2]{Yi RONG}
\author[1]{Tongyan Hua}
\author[1]{Jing OU}
\author[1]{Zhuoxiao Li}
\author[1]{Shuai Zhang}
\author[2]{Fangneng Zhan}
\author[1]{Wufan Zhao}

\affiliation[1]{The Hong Kong University of Science and Technology (Guangzhou)}
\affiliation[2]{The Hong Kong University of Science and Technology}
\venue{ICLR 2027}

\abstract{
We present \textbf{VibeArena}, which builds executable 3D worlds in code and improves construction knowledge and agent harness policies using construction and execution experience.
The challenge is to reuse successful builds and repairs while preserving relations between object mechanisms and spatial context.
Therefore, VibeArena links scene layout, object geometry, articulation, physical properties, and tasks in a shared world program that coordinates multiple agents.
Hierarchical intermediate representations carry interaction constraints into code-based object generation, while execution feedback directs targeted revisions to structures that determine task feasibility.
Validated builds provide templates, accepted repairs provide conditional rules, and their histories refine inspection and repair scheduling.
Self-evolution consolidates construction experience into reusable templates, conditional rules, and scheduling policies, with rules and policies validated across scenes and refined or retired as evidence accumulates.
Experiments demonstrate leading performance in object and scene generation quality, physical stability, and downstream tasks, with visual examples of diverse scenes and detailed articulated assets.
VibeArena uses lessons from building and testing worlds to improve how it constructs later worlds.
}

\begin{document}
\maketitle
\begin{figure}[!htbp]
    \centering
    \includegraphics[width=\linewidth]{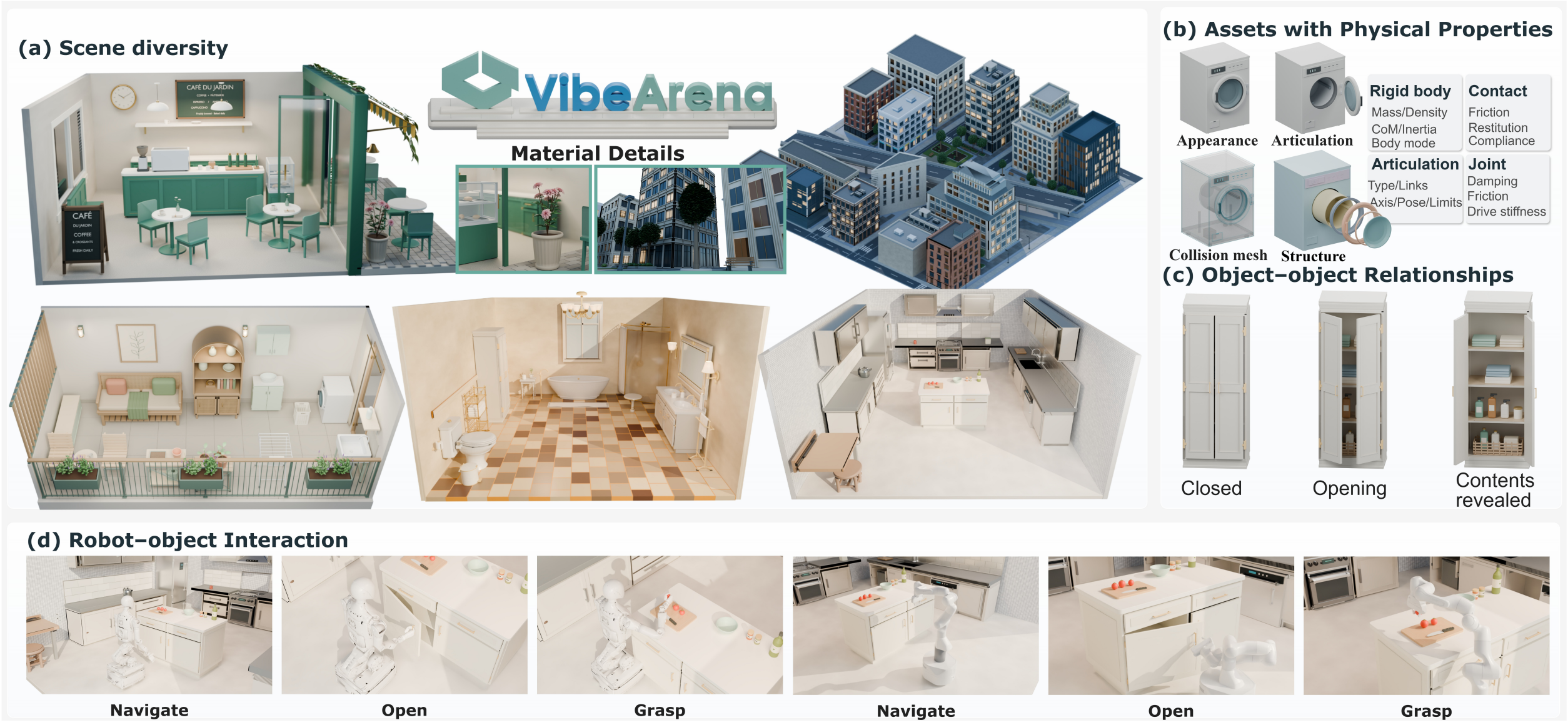}
    \caption{VibeArena generates (a) diverse environments with (b) structurally complex, physically specified assets. (c) Objects include internal contents accessible through articulated mechanisms, and (d) the worlds support interaction with different robot embodiments.}
    \label{fig:teaser}
\end{figure}

\section{Introduction}
\label{sec:introduction}

A generated world can look complete yet fail as soon as an embodied agent tries to use it~\citep{li2023behavior,nasiriany2026robocasa365}.
Each interaction tests whether object mechanisms, spatial layout, and physical behavior work together~\citep{wang2026embodiedgen}.
Building such worlds goes beyond generating their appearance: they need to work when an agent acts (Fig.~\ref{fig:teaser}).

\begin{figure}[t]
    \centering
    \includegraphics[width=\linewidth]{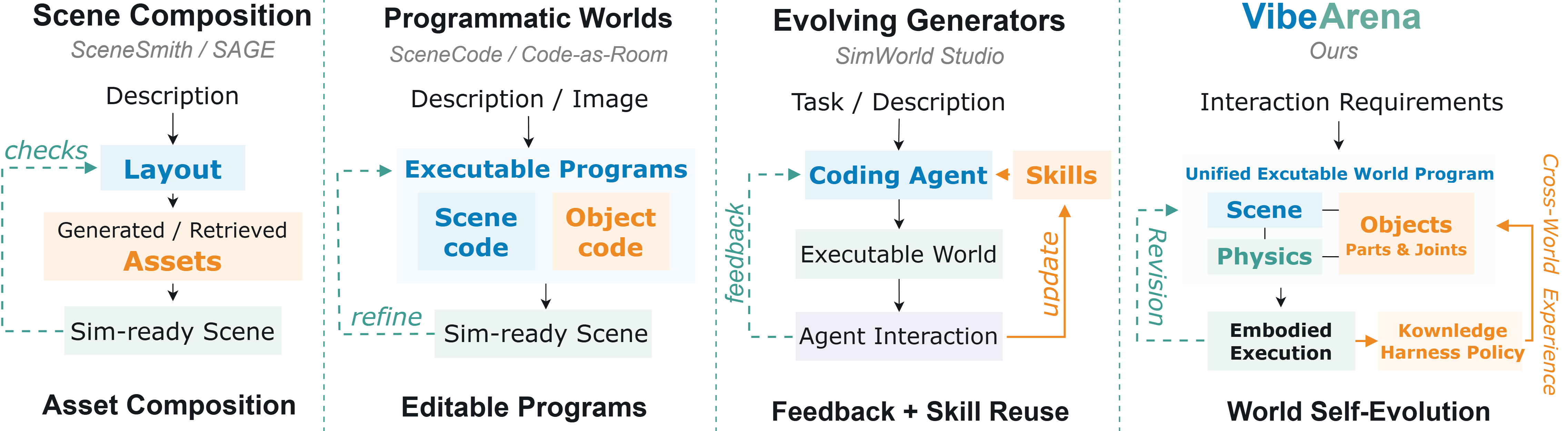}
    \caption{From world generation to generator self-evolution. VibeArena builds executable worlds through code and uses construction and execution experience to improve its construction knowledge and agent harness.}
    \label{fig:paradigm_comparison}
\end{figure}

Recent advances make these worlds increasingly accessible through language-driven generation and editable scene programs.
General-purpose LLM agents can turn language into 3D scene code~\citep{tang2026bvb, xu2026deepseek}.
Specialized generators add simulation-ready layouts and assets~\citep{pfaff2026scenesmith,xia2026sage}, while executable representations make construction editable~\citep{wang2026scenecode,yang2026code} (Fig.~\ref{fig:paradigm_comparison}).
Yet these capabilities alone do not reveal the cause of a failed embodied interaction: an object may appear faulty because of its relation to nearby objects.
Repair thus requires linking task requirements to object mechanisms and spatial context.

Consider a cabinet whose door, contents, and nearby furniture are generated at different stages.
When opening or retrieval fails, a repair loop focused on the cabinet may repeatedly edit its geometry while overlooking the blocked door swing or insufficient access space.
Preserving these relations throughout construction provides scene context for object modeling and links failures to the relevant construction decisions.
We express them in a shared world program, linking interaction requirements to scene relations, object parts, joints, and physical properties.
This supports a code-driven, \textit{vibe} workflow in which users describe a world's intended activities and character, and the generator develops the corresponding structures through editable code.

Constructing and testing these editable worlds also produces reusable experience~\citep{kang2026simworld,chen2026agentic}.
A validated cabinet provides a mechanism template; a successful clearance edit yields a rule relating door swing to nearby furniture~\citep{ran2026pair2scene}.
Failed door edits followed by a layout fix motivate an earlier spatial check.
These lessons can improve both what a generator builds and how it checks and revises worlds~\citep{yu2026recursive,wei2026evo,wang2026metaskill,zheng2026dream}.
Repeated feedback can also fit experience to the worlds that produced it~\citep{xia2026rrsi}, motivating independent confirmation and continued review of retained experience.

We present \textbf{VibeArena}, which builds executable 3D worlds in code and improves construction knowledge and the agent harness using construction and execution experience (Fig.~\ref{fig:pipeline}).
Multiple agents coordinate construction through hierarchical intermediate representations (IRs) that carry interaction requirements and layout constraints into a shared world program linking scene layout, object geometry, articulation, physical properties, and tasks.
Code-based object generation uses this context to construct articulated assets, while simulation tests the resulting interactions and supplies execution feedback for targeted program revision.
Realization mappings link requirements to structures and associate execution feedback with construction decisions, and build dependencies determine which assets an edit regenerates.
Across worlds, validated builds provide templates, accepted repairs provide conditional rules, and their histories refine inspection and repair scheduling.
We consolidate these updates individually through cross-scene validation,
with later evidence guiding refinement or retirement.
The world programs, construction knowledge, and agent harness evolve while the underlying generation models and embodied controller remain fixed.

VibeArena self-evolves on two benchmarks~\mbox{\citep{pfaff2026scenesmith,feng2026funcroom}}. It leads the scene-quality comparison on SceneEval-30~\mbox{\citep{tam2026sceneeval}} and the separate object-quality and physical-stability comparisons. A cross-system experiment shows that learning from past builds and tests also improves executable 3D world generation under a general-purpose agent harness, which supports self-evolution as a general design principle for world-building agents.
\mbox{Our contributions are:}
\begin{itemize}
    \item \begingroup \textbf{An interaction-driven framework for executable world generation.} VibeArena carries the same interaction requirements through construction, simulation, and repair. This lets VibeArena diagnose and repair failures at multiple scales, from how a single object part moves to how the entire scene supports an embodied task.\endgroup
    \item \textbf{Unified, fine-grained world construction.} Hierarchical IRs coordinate these agents through a shared world program linking scene layout, object geometry, articulation, physical properties, and tasks. These links carry interaction constraints and scene context into code-based object generation and trace execution feedback to the relevant structures.
    \item \textbf{Self-evolution from construction experience.}
    VibeArena distills construction and execution experience into reusable knowledge with explicit applicability conditions and harness policies for inspection and repair scheduling. 
\end{itemize}

\section{Related Work}
\label{sec:related_work}

\paragraph{From Interactive Assets to Executable Worlds.}
An executable world requires both usable objects and the scene relations that make their use possible.
Object generation has advanced from geometry and appearance~\citep{xiang2026native} to compositional parts~\citep{chen2025partgen,yang2026holopart,lin2026partcrafter} and simulation-ready articulation~\citep{cao2026physx,cao2026physx1,wu2026urdf}; programmatic modeling makes such structures explicit and revisable~\citep{jones2020shapeassembly,dai2026meshcoder,le2025articulate,zhou2026articraft}.
At scene scale, procedural and agentic systems coordinate assets through spatial constraints and physical checks~\citep{raistrick2024infinigen,yang2024holodeck,pfaff2026scenesmith,xia2026sage,wang2026embodiedgen, cheng2026ego2world}, while executable representations make assembled worlds editable~\citep{yang2026code,wang2026scenecode,feng2026funcroom,xiao2026beyond}.
Tool-based world building~\citep{ning2026vibeworlding}, recursive scene programs~\citep{li2026recursive}, and code-maintained world states~\citep{lehrach2026code} further develop this programmatic direction.
Recent systems integrate asset generation, affordance annotation, and task-driven scene assembly with stateful editing~\citep{wang2026embodiedgen, wang2026code}.
VibeArena links interaction requirements to object mechanisms and surrounding layout through realization mappings.
These links support targeted repair, while accepted revisions yield conditional knowledge for subsequent construction.

\paragraph{Environment Design for Embodied Agents.}
A generated world also matters through the tasks it affords an embodied agent.
Adaptive curricula select or evolve environments according to solution transfer or the challenge they present to a learner~\citep{wang2019paired,dennis2020emergent,parker2022evolving}.
Language models have been used to create tasks and simulator code for robot learning~\citep{wang2024gensim,wang2023robogen}, and agent performance can guide subsequent changes to configurations, terrain, or executable tasks~\citep{zala2024envgen,liang2024eurekaverse,faldor2025omni}.
SimWorld Studio combines environment generation with navigation curricula that adapt to learner performance~\citep{kang2026simworld}.
These works show how feedback can shape an agent's training experiences.
In our construction loop, a fixed diagnostic controller tests whether a generated world supports its requested interactions, and the resulting evidence guides world repair.
What should later worlds learn from successful construction and repair?

\paragraph{Self-Evolution of Agentic Generators.}
Successful construction and repair reveal both reusable structural conditions and better inspection and revision strategies.
SimWorld Studio turns verifier feedback into reusable tools and procedural skills for UE5 environment generation~\citep{kang2026simworld}.
More generally, reflection and executable skill libraries retain feedback or behaviors across tasks~\citep{shinn2023reflexion,wang2023voyager}, while long-horizon agent systems turn execution traces into localized memory or harness updates~\citep{yu2026recursive,wei2026evo,liu2026spade}.
Work on evolving improvement strategies also changes the procedure used to produce later solutions~\citep{wang2026metaskill,zheng2026dream}.
Regularized harness evolution addresses overfitting to repeatedly reused tasks by constraining candidate proposals and selection and pruning unproductive components~\citep{xia2026rrsi}.
Compared with SimWorld Studio, VibeArena learns better ways to place objects with moving parts and to detect and repair layout and physics errors in generated scenes.
The learned policies help embodied agents interact more successfully with generated worlds in our ablation and reduce generation costs on validation cases.
Our ablations isolate knowledge and harness contributions and compare conditional knowledge with retrieved examples and plain summaries under matched retrieval and context budgets.
Appendix Tab.~\ref{tab:related_world_systems} compares related systems.

\section{Method}
\label{sec:method}

\begin{figure}[!t]
    \centering
    \includegraphics[width=\linewidth]{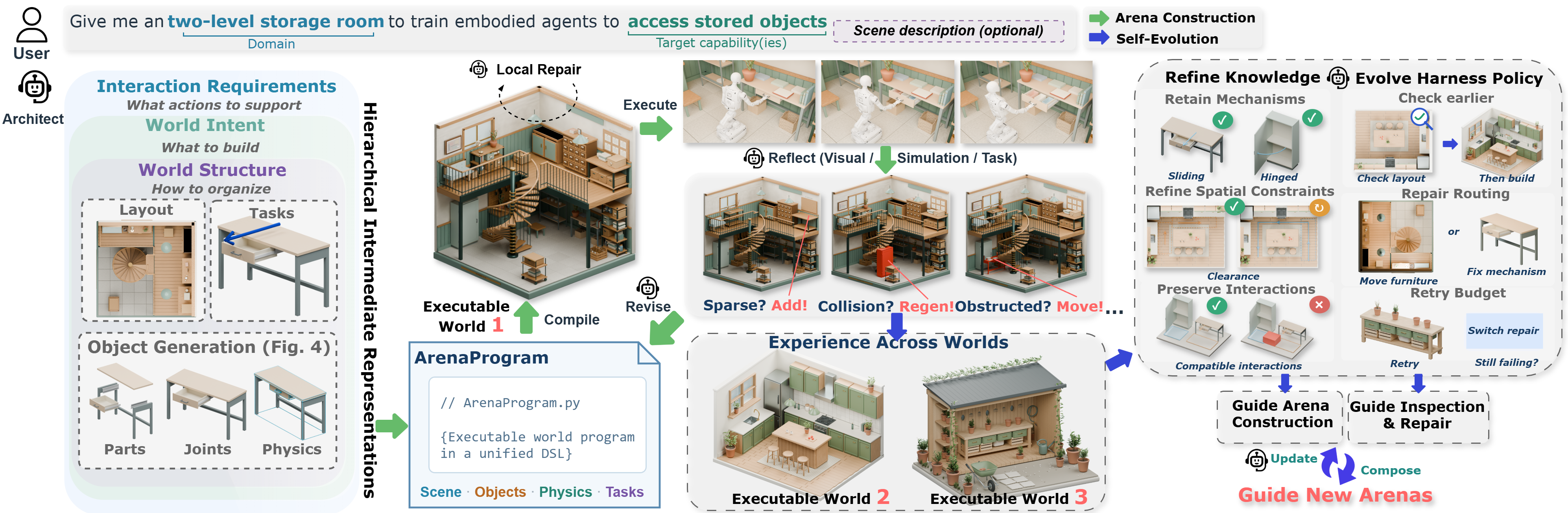}
    \caption{Overview of VibeArena. World construction (green) turns interaction requirements into executable 3D worlds through code; self-evolution (blue) uses construction and execution experience to improve construction knowledge and the agent harness.}
    \label{fig:pipeline}
\end{figure}

VibeArena turns interaction requirements into executable 3D worlds through code, coordinating multiple agents through a shared world program (Fig.~\ref{fig:pipeline}).
Section~\ref{sec:construction} explains hierarchical world construction, Section~\ref{sec:revision} covers execution-guided revision, and Section~\ref{sec:self_evolution} describes how validated experience updates construction knowledge and the agent harness for later worlds.

\subsection{Hierarchical World Construction}
\label{sec:construction}
\label{sec:world_program}

The Architect agent (Fig.~\mbox{\ref{fig:pipeline}}) turns a natural-language request into structured records called \emph{intermediate representations (IRs)}. They specify the embodied agent's actions, the objects and space needed for them, and how to lay out the scene. Construction agents use them to fill \emph{ArenaProgram}.

\paragraph{ArenaProgram.}
We represent a world with ArenaProgram, a Python dataclass serialized as JSON (Tab.~\mbox{\ref{tab:arena_program_fields}}).
It stores executable specifications and their construction metadata:
\begin{equation}
P = (S, O, \Phi, U, T; \mathcal R, \mathcal B),
\end{equation}
where $S$ specifies scene regions, placements, and spatial relations; $O$ describes object geometry, materials, parts, and joints; $\Phi$ defines physical properties; and $U$ and $T$ specify operations and tasks.
Shared entity identifiers connect these components.
For example, a retrieval task refers to a target inside a cabinet, an opening operation addresses its door joint, and the scene records the relevant containment and spatial relations.
These references retain the same entity identities through construction and simulation.
This common representation allows a revision to address both an object's internal structure and its relation to the surrounding scene.

\begin{table}[!htbp]
    \centering
    \caption{Fields and data types in ArenaProgram.}
    \label{tab:arena_program_fields}
    \begingroup
    \small
    \setlength{\fboxsep}{4pt}%
    \setlength{\tabcolsep}{0pt}%
    \newcommand{\arenaField}[2]{\makebox[1.6em][l]{#1}\textbf{#2}}%
    \colorbox{white}{%
        \begin{tabular}{@{}p{.15\linewidth}@{\hspace{.01\linewidth}}p{.20\linewidth}@{\hspace{.015\linewidth}}p{\dimexpr.625\linewidth-2\fboxsep\relax}@{}}
        \toprule
        \textbf{Field} & \textbf{Data type} & \textbf{What it specifies} \\
        \midrule
        \arenaField{$S$}{Scene} & \texttt{SceneSpec} & \raggedright\footnotesize \textbf{Lays out the world.} Sets the coordinate frame, bounds, and regions, then records structures, object poses and relations, clearances, and robot setup. \tabularnewline
        \addlinespace[.5pt]
        \arenaField{$O$}{Objects} & \texttt{ObjectSpec} list & \raggedright\footnotesize \textbf{Describes what to build.} Describes the object and its relations, specifies its geometry, parts, materials, joints, and interaction anchors, and records its generation backend. \tabularnewline
        \addlinespace[.5pt]
        \arenaField{$\Phi$}{Physics} & \texttt{PhysicsSpec} list & \raggedright\footnotesize \textbf{Governs motion and contact.} Sets mass, density, center of mass, inertia, friction, restitution, and joint dynamics. \tabularnewline
        \addlinespace[.5pt]
        \arenaField{$U$}{Operations} & \texttt{OperationSpec} list & \raggedright\footnotesize \textbf{Specifies how to act.} Chains simulator primitives with arguments and preconditions. Sets success and failure transitions, retries, and timeouts. \tabularnewline
        \addlinespace[.5pt]
        \arenaField{$T$}{Tasks} & \texttt{TaskSpec} list & \raggedright\footnotesize \textbf{Defines the objective.} Sets initial conditions, goals, constraints, and available operations. Defines success and failure conditions and evaluation settings. \tabularnewline
        \bottomrule
        \end{tabular}%
    }
    \endgroup
\end{table}

The metadata retains the purpose and dependencies of construction decisions.
\emph{Realization mappings} $\mathcal R$ link requirements to the decisions and entities that implement them, allowing feedback on an interaction to be traced to the relevant structure.
\emph{Build dependencies} $\mathcal B$ record the inputs used to generate each asset and determine what an edit regenerates.
For the cabinet example, realization mappings connect the access requirement to the door mechanism and the surrounding layout decisions.
Build dependencies then distinguish a placement-only revision, which can reuse geometry, from a change to parts or interfaces that rebuilds affected assets.
Appendix~\ref{app:construction} details these mappings and the compilation procedure.

\paragraph{Hierarchical Intermediate Representations.}
Fig.~\mbox{\ref{fig:pipeline}} shows three nested layers. At the outer layer, \emph{Interaction Requirements} define the actions the world must support.
The Architect agent uses the domain and capability profiles to derive the interaction challenge and world intent together while preserving the requested activities.
Within those requirements, \emph{World Intent} specifies what to build and the conditions it must provide. The innermost layer, \emph{World Structure}, organizes tasks and defines a layout plan with functional groups, required objects, spatial relations, and access clearances.
Object specifications (Tab.~\ref{tab:arena_program_fields}) carry the spatial relations and clearances into synthesis.
VibeArena checks each IR's structure and references before passing it to the next stage.
Construction checks and execution then assess the assembled world.
Appendix~\mbox{\ref{app:construction}} describes these records and follows an example from planning through compilation.

\begin{figure}[!t]
    \centering
    \includegraphics[width=\linewidth]{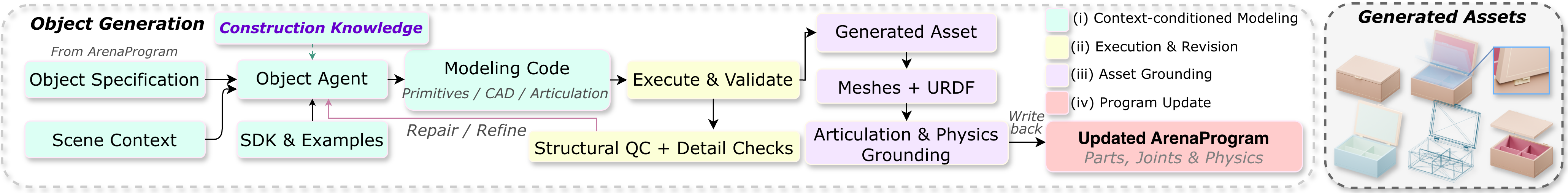}
    \caption{Object generation pipeline and examples of generated articulated assets.}
    \label{fig:object_generation}
\end{figure}

\paragraph{Object Generation.}
Object generation wraps and adapts Articraft's modeling SDK and compiler~\citep{zhou2026articraft} for scene-conditioned synthesis; VibeArena supplies object requirements, scene context, reusable construction knowledge, and execution feedback (Fig.~\ref{fig:object_generation}).
\textit{(i) Context-conditioned modeling.} The object agent combines ArenaProgram's object specification and scene context with construction knowledge, SDK resources, and examples.
It writes code for geometry, materials, semantic parts, and articulation using primitives and CAD operations.
\textit{(ii) Execution and revision.} Code execution is followed by structural quality control (QC) and detail checks; compiler feedback and rendered observations guide code repair and refinement.
\textit{(iii) Asset grounding.} The generated asset is exported as meshes and URDF, binding realized parts and joint topology to the object specification.
Geometry-conditioned predictions supply physical parameters; collision geometry and assigned mass determine inertial properties.
\textit{(iv) Program update.} Grounded parts, joints, and physical properties are written back to ArenaProgram for scene assembly and simulation.

\subsection{Executable Worlds and Task Execution}
\label{sec:revision}

Simulation-ready scenes still require an embodied check of whether intended interactions work.
VibeArena uses execution evidence to revise the world while keeping the diagnostic controller fixed.

\paragraph{Executable World.}
We instantiate the compiled ArenaProgram with the embodied agent through a simulator backend interface.
Our current implementation uses Genesis~\citep{genesis2026genesisworld}.
Generated assets are placed according to the scene layout, with articulation and physical properties bound to simulator entities.
Object, part, and joint identifiers are preserved across the program and runtime, so task references and observations address the same structures.
The resulting executable world can be exported and reloaded with its tasks and initial state, providing a common interface for repeated embodied execution.

\paragraph{Execute.}
Tasks express the intended interactions as initial conditions, goals, and constraints over the world state.
An execution-time task planner produces a sequence of supported operations for the current task and world state.
The embodied controller executes these through fixed motion, gripper, and simulation-step primitives.
A shared reset protocol allows the same task conditions and seeds to be replayed across world revisions.
Task progress and success are evaluated from simulator state, while execution traces retain observations, contacts, collisions, and the operation at which a failure occurs.
This connects the intended use of a world to the physical behavior of its generated structures.

\paragraph{Reflect and Revise.}
Execution evidence is combined with geometric checks and synchronized visual observations to locate mismatches between intended and realized interactions.
Task failures indicate where an intended interaction breaks down; geometric, visual, and physical evidence helps distinguish construction defects from execution failures.
Shared identifiers and realization mappings associate the findings with relevant program components, while inspection or controlled probes can resolve ambiguous cases.
A world reasoner proposes patches $\Delta$ to the accepted program at the implementation, object, scene, or physics layer.
Execution state $x_t$ and a candidate program revision follow different updates:
\begin{equation}
x_{t+1}=F_P(x_t,a_t),\qquad P^{\mathrm{cand}}=\operatorname{Apply}(P,\Delta),
\end{equation}
where $F_P$ is simulator dynamics and $a_t$ a controller action.
Each candidate is recompiled and evaluated on the same tasks.
Acceptance requires valid construction and execution, preservation of task intent and safety, resolution of the targeted issue, and no new detected gaps or protected-task regressions.
The resulting program and evidence support subsequent execution and supply construction experience for self-evolution.
Appendix~\ref{app:revision} details diagnosis and revision acceptance.

\subsection{Experience-Guided Self-Evolution}
\label{sec:self_evolution}
\label{sec:harness_adaptation}

Construction and execution provide lessons for subsequent world generation~\citep{kang2026simworld}.
VibeArena distills these lessons into construction knowledge and agent harness policies.
Construction knowledge guides object structure and spatial relations; harness policies guide inspection and repair scheduling.

\paragraph{Construction knowledge.}
Construction knowledge comprises validated templates and conditional repair rules.
Templates preserve part proportions, joints, and relative relations; rules link a revolute or prismatic mechanism to a neighboring object or contained target.
Rule features encode normalized joint-local position and size, joint range, and available motion targets, preserving structural context without world-specific names or coordinates.

Rule induction selects measured features changed by an accepted repair and places interval boundaries between their original and validated values, retaining the remaining context.
Semantic and mechanism matching then determines applicability in new worlds; every guided construction or repair undergoes full validation.
Boundary tests can extend conditions, add exclusions, or withdraw conflicting rules.
Task failure alone leaves feasibility unresolved, and ambiguous bindings, missing measurements, or conflicting evidence cause abstention.

\paragraph{Agent harness policies.}
Construction traces suggest better inspection and repair schedules: repeated object repairs followed by a successful layout revision can motivate an earlier spatial check.
Policies map construction stage, issue evidence, prior attempts, and budget to check ordering, repair routing, or retry allocation, preserving available actions and validation criteria.
For validation, each candidate is compared with the current schedule on two to four inputs excluded from its proposal sources, using matched worlds, tasks, models, seeds, and budgets.
Both schedules pass full validation on every input; acceptance requires no increase in calls, tokens, or time on any input and a strict reduction somewhere.

\paragraph{Experience consolidation.}
To control overfitting, we validate each rule or policy update on learning scenes excluded from its supporting traces.
After activation, subsequent uses record applicability, outcomes, and costs; repeated failures trigger paired revalidation with the entry disabled.
Confirmed regressions prompt refined conditions or retirement; ambiguous failures remain unresolved.
Updates occur between construction runs, with evaluation snapshots unchanged.

Appendices~\ref{app:knowledge}, \ref{app:harness}, \ref{sec:evolution_protocol}, and~\ref{app:consolidation} detail knowledge induction, policy validation, experience snapshots, and consolidation.

Appendix~\mbox{\ref{app:interpretable_evolution}} documents four local revisions and shows what evidence VibeArena records about the applicability and validation of its rules and policies.

\section{Experiments}
\label{sec:experiments}

We structure the main experiments around four questions:
(1) Does construction experience improve world generation over successive evolution rounds (Section~\ref{sec:exp_evolution})?
(2) How does VibeArena compare with methods in scene quality, object quality, and physical stability (Section~\ref{sec:exp_construction})?
(3) How do construction components, self-evolution sources, experience representation, and experience consolidation affect performance (Section~\ref{sec:exp_ablation})?
(4) Can an embodied controller complete tasks in the generated worlds (Section~\ref{sec:exp_policy})?

\subsection{Experimental Setup}
\label{sec:experiment_setup}

We collect construction experience from 85 descriptions from the SceneSmith dataset and 50 from the Function-Room dataset~\citep{feng2026funcroom}, then test transfer on 30 disjoint SceneEval descriptions.
Scene baselines include HSM~\citep{pun2026hsm}, LayoutVLM~\citep{sun2025layoutvlm}, SceneWeaver~\citep{yang2026sceneweaver}, SceneSmith~\citep{pfaff2026scenesmith}, SAGE~\citep{xia2026sage}, SceneCode~\citep{wang2026scenecode}, Code as Room~\citep{yang2026code}, and FuncRoom-Agent~\citep{feng2026funcroom}.
We also evaluate general agents built on GPT-6 Astra and DS-V4.1-Flash~\citep{xu2026deepseek} with access to the same 3D modeling tools, authoring resources, and per-world resource limits as VibeArena; each evaluation uses the applicable subset.
SceneEval~\citep{tam2026sceneeval} measures object count (CNT), attributes (ATR), object--object (OOR) and object--architecture (OAR) relations, support (SUP), accessibility (ACC), navigability (NAV), collisions (COL), and out-of-bounds placement (OOB).
On Function-Room learning descriptions, we report functional-zone coverage (FZC), functional-object coverage (FOC), and valid, relevant object rate (FOP).
We use GPTEval3D~\citep{wu2024gpt} for object quality, stability and displacement for passive physics, and task success for embodied interaction.
Unless otherwise specified, results average five independent evolution runs.

\noindent\textit{Further experimental details are in Appendix~\ref{app:experiments}. Mesh (.glb) files for the visualized 3D models are provided in the supplementary material.}

\subsection{Generator Self-Evolution}
\label{sec:exp_evolution}

\begin{figure}[!htbp]
    \centering
    \includegraphics[width=\linewidth]{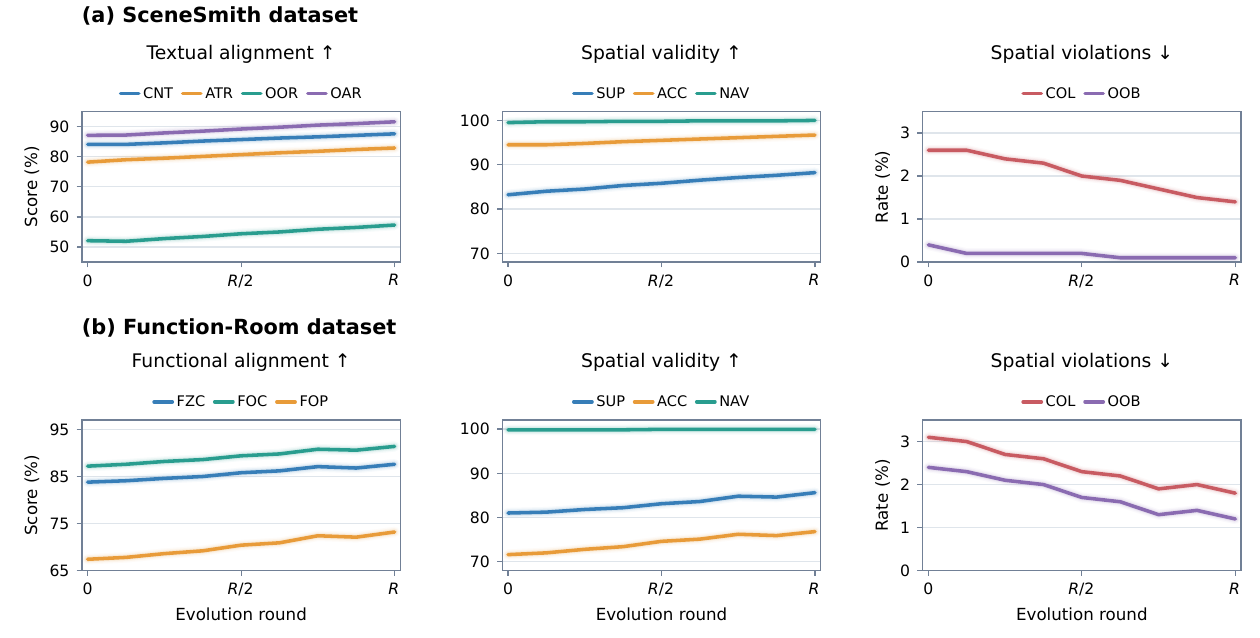}
    \caption{Generation quality on learning descriptions from the SceneSmith and Function-Room datasets.}
    \label{fig:evolution_quality}
\end{figure}

To assess whether construction experience can improve subsequent world generation, we partition the 135 learning descriptions from the SceneSmith and Function-Room datasets into eight sequential evolution rounds and repeat the full eight-round process independently five times with different random seeds.
The generation models, tools, and per-world resource limits remain fixed as construction knowledge and agent harness policies evolve.
Fig.~\ref{fig:evolution_quality} tracks progress on these learning inputs; Section~\ref{sec:exp_construction} tests transfer to unseen descriptions on the independent SceneEval-30 test set.

\paragraph{Reusable experience.}
Fig.~\ref{fig:evolution_quality} shows improved textual and functional alignment alongside fewer spatial violations on the learning descriptions.
Support and accessibility improve over successive rounds, whereas navigability remains near saturation.
These joint gains suggest that accumulated experience helps coordinate requested content with spatial constraints, improving alignment without sacrificing spatial validity while the generation models remain fixed.

\subsection{Executable World Generation}
\label{sec:exp_construction}

We compare initial and evolved VibeArena with external baselines on scene quality, object fidelity, and executability, freezing cross-world experience during testing. These comparisons assess complete methods; Section~\ref{sec:exp_ablation} isolates VibeArena components.

\begin{figure}[!htb]
    \centering
    \includegraphics[width=0.95\linewidth]{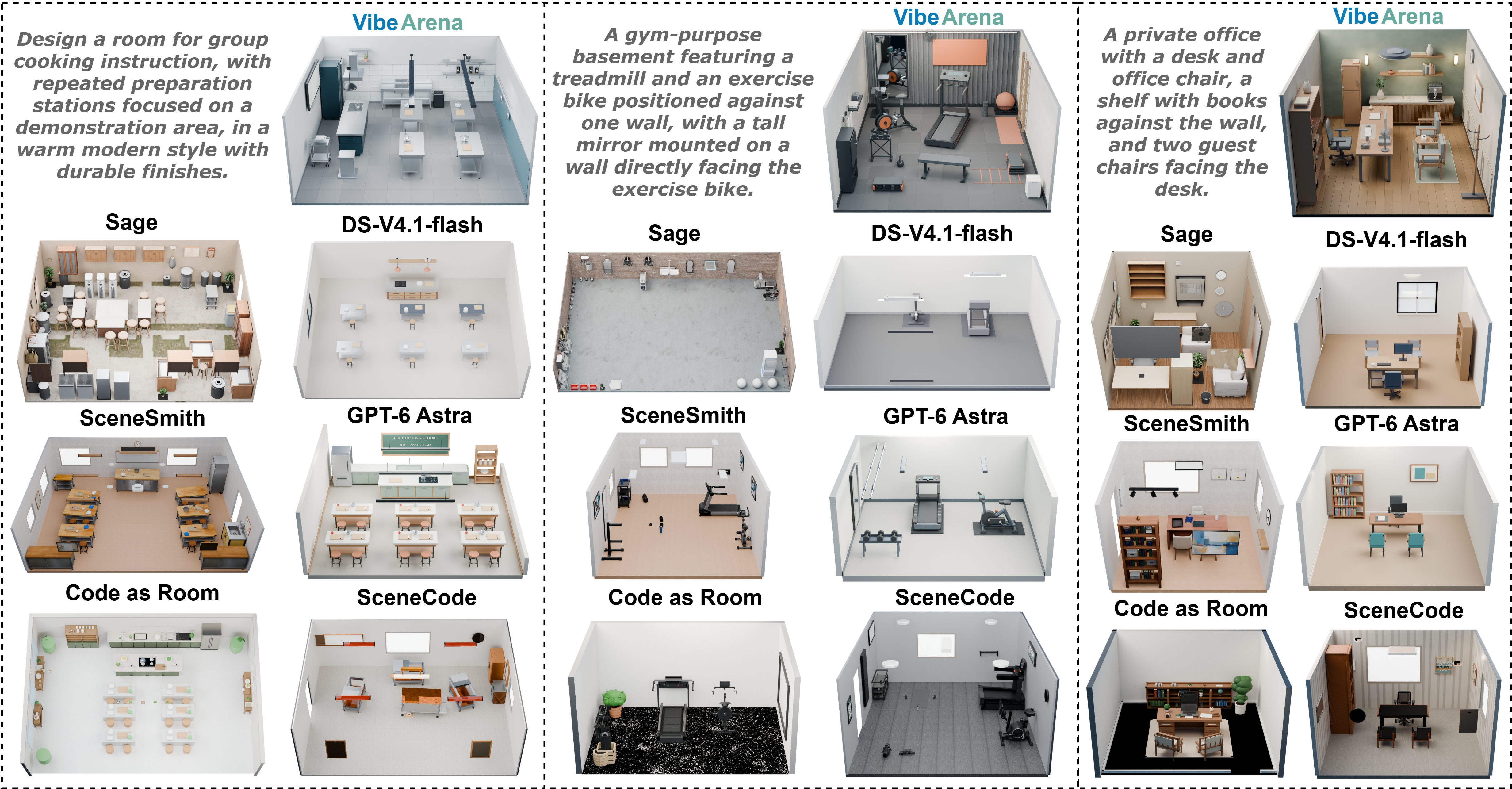}
    \caption{Qualitative scene comparisons for three room requests.}
    \label{fig:scene_comparison}
\end{figure}

\paragraph{Scene quality.}
VibeArena combines strong object--object and object--architecture relations with low collision rates even before evolution (Tab.~\ref{tab:scene_generation}).
This joint advantage supports coordinated scene and object construction through the shared world program, preserving relational alignment without sacrificing spatial validity.
Fig.~\ref{fig:scene_comparison} shows qualitative comparisons on randomly sampled room requests from the SceneSmith, Function-Room, and SceneEval datasets.
Fig.~\mbox{\ref{fig:qualitative_views}} shows additional views of the three worlds in Fig.~\mbox{\ref{fig:pipeline}}.

\paragraph{Transfer of construction experience.}
The evolved generator better preserves requested relations while reducing spatial conflicts on unseen descriptions.
These joint gains suggest that construction knowledge and harness policies improve subsequent world construction rather than merely retaining scene-specific fixes.
Appendix~\ref{app:paired_improvement} reports paired changes and confidence intervals.

\paragraph{Object quality.}
VibeArena leads all five criteria in Tab.~\ref{tab:asset_quality}, combining prompt fidelity with plausible geometry and coherent surface detail.
The matched-backend Articraft analysis in Appendix~\ref{app:object_attribution} further shows that scene context and construction knowledge improve object quality and operation success under the same modeling backend.

\begin{table}[t]
    \centering
    \caption{Scene generation on 30 SceneEval descriptions (\%). Dark to light green marks the top three distinct method means, respectively.}
    \label{tab:scene_generation}
    \footnotesize
    \setlength{\tabcolsep}{0pt}
    \begin{tabular*}{\linewidth}{@{\extracolsep{\fill}}lrrrrrrrrr@{}}
        \toprule
        Method & CNT $\uparrow$ & ATR $\uparrow$ & OOR $\uparrow$ & OAR $\uparrow$ & SUP $\uparrow$ & ACC $\uparrow$ & NAV $\uparrow$ & COL $\downarrow$ & OOB $\downarrow$ \\
        \midrule
        HSM & 53.3{\tiny\textpm9.3} & 58.1{\tiny\textpm14.7} & 22.3{\tiny\textpm12.3} & 50.0{\tiny\textpm10.4} & 70.9{\tiny\textpm7.2} & 85.8{\tiny\textpm4.8} & 99.1{\tiny\textpm1.0} & 18.4{\tiny\textpm6.8} & 7.4{\tiny\textpm3.6} \\
        LayoutVLM & 64.2{\tiny\textpm8.0} & 31.1{\tiny\textpm13.7} & 27.2{\tiny\textpm12.1} & 53.1{\tiny\textpm14.8} & 25.7{\tiny\textpm7.7} & 93.3{\tiny\textpm5.2} & \rankcell{rankFirst}{100.0{\tiny\textpm0.0}} & 21.1{\tiny\textpm10.0} & 5.9{\tiny\textpm3.5} \\
        SAGE & 56.4{\tiny\textpm10.4} & 51.4{\tiny\textpm13.6} & 24.6{\tiny\textpm12.0} & 48.2{\tiny\textpm11.2} & 59.6{\tiny\textpm8.1} & 71.4{\tiny\textpm7.6} & 97.2{\tiny\textpm2.6} & 21.3{\tiny\textpm7.4} & 4.6{\tiny\textpm2.8} \\
        SceneWeaver & 58.9{\tiny\textpm11.2} & 49.3{\tiny\textpm12.9} & 27.9{\tiny\textpm13.6} & 51.3{\tiny\textpm10.1} & 46.4{\tiny\textpm6.2} & 86.4{\tiny\textpm8.4} & 93.3{\tiny\textpm5.7} & 25.9{\tiny\textpm14.7} & 1.6{\tiny\textpm0.3} \\
        SceneSmith & 78.8{\tiny\textpm6.7} & 71.6{\tiny\textpm9.4} & 37.2{\tiny\textpm13.3} & 72.4{\tiny\textpm10.3} & 66.7{\tiny\textpm4.0} & 52.2{\tiny\textpm8.7} & 97.8{\tiny\textpm2.1} & 18.1{\tiny\textpm4.8} & 0.6{\tiny\textpm0.7} \\
        SceneCode & 79.4{\tiny\textpm6.0} & 74.0{\tiny\textpm11.7} & 32.6{\tiny\textpm12.6} & 61.1{\tiny\textpm12.6} & 44.3{\tiny\textpm12.8} & 74.2{\tiny\textpm9.1} & \rankcell{rankFirst}{100.0{\tiny\textpm0.0}} & 11.3{\tiny\textpm4.3} & \rankcell{rankThird}{0.4{\tiny\textpm0.9}} \\
        Code as Room & 57.2{\tiny\textpm16.1} & 59.8{\tiny\textpm15.5} & 16.7{\tiny\textpm13.2} & 46.9{\tiny\textpm10.3} & 27.3{\tiny\textpm13.7} & 56.1{\tiny\textpm6.7} & \rankcell{rankSecond}{99.9{\tiny\textpm0.1}} & 28.9{\tiny\textpm4.3} & 0.7{\tiny\textpm0.5} \\
        FuncRoom-Agent\textsuperscript{*} & \rankcell{rankThird}{82.4{\tiny\textpm9.5}} & 76.8{\tiny\textpm11.3} & \rankcell{rankThird}{38.1{\tiny\textpm15.1}} & \rankcell{rankThird}{74.0{\tiny\textpm13.9}} & \rankcell{rankThird}{72.8{\tiny\textpm8.3}} & \rankcell{rankThird}{93.5{\tiny\textpm10.6}} & \rankcell{rankFirst}{100.0{\tiny\textpm0.0}} & \rankcell{rankThird}{10.7{\tiny\textpm7.8}} & \rankcell{rankSecond}{0.3{\tiny\textpm0.2}} \\
        \midrule
        GPT-6 Astra agent & 72.4{\tiny\textpm8.1} & \rankcell{rankThird}{77.2{\tiny\textpm11.4}} & 32.8{\tiny\textpm13.6} & 65.4{\tiny\textpm11.8} & 62.1{\tiny\textpm7.9} & 70.6{\tiny\textpm8.8} & 98.4{\tiny\textpm1.6} & 19.2{\tiny\textpm5.8} & 2.1{\tiny\textpm1.4} \\
        DS-V4.1-Flash agent & 67.6{\tiny\textpm9.2} & 70.0{\tiny\textpm12.6} & 29.4{\tiny\textpm13.1} & 60.8{\tiny\textpm12.4} & 57.8{\tiny\textpm8.6} & 66.2{\tiny\textpm9.1} & 97.9{\tiny\textpm2.0} & 22.4{\tiny\textpm6.4} & 2.6{\tiny\textpm1.7} \\
        \midrule
        VibeArena (initial) & \rankcell{rankSecond}{83.8{\tiny\textpm7.1}} & \rankcell{rankSecond}{78.6{\tiny\textpm10.2}} & \rankcell{rankSecond}{51.4{\tiny\textpm12.6}} & \rankcell{rankSecond}{86.8{\tiny\textpm9.4}} & \rankcell{rankSecond}{83.6{\tiny\textpm5.4}} & \rankcell{rankSecond}{94.2{\tiny\textpm6.8}} & \rankcell{rankThird}{99.6{\tiny\textpm0.4}} & \rankcell{rankSecond}{2.8{\tiny\textpm2.2}} & \rankcell{rankSecond}{0.3{\tiny\textpm0.3}} \\
        VibeArena (evolved) & \rankcell{rankFirst}{87.2{\tiny\textpm6.4}} & \rankcell{rankFirst}{82.4{\tiny\textpm9.1}} & \rankcell{rankFirst}{56.8{\tiny\textpm11.8}} & \rankcell{rankFirst}{91.2{\tiny\textpm8.6}} & \rankcell{rankFirst}{87.8{\tiny\textpm4.8}} & \rankcell{rankFirst}{96.4{\tiny\textpm5.8}} & \rankcell{rankFirst}{100.0{\tiny\textpm0.0}} & \rankcell{rankFirst}{1.6{\tiny\textpm1.4}} & \rankcell{rankFirst}{0.1{\tiny\textpm0.1}} \\
        \bottomrule
    \end{tabular*}
    \par\smallskip
    {\raggedright\scriptsize \textsuperscript{*}Code not publicly released.\par}
\end{table}

\paragraph{Physical stability.}
To test passive physics under matched simulation conditions, Tab.~\ref{tab:interaction_worlds} compares VibeArena with SceneSmith, SAGE, and SceneCode, whose outputs provide the physical or articulation information needed for the shared gravity test.
VibeArena leads all four measures, indicating that its assembled worlds better preserve object poses under gravity and avoid large shifts before interaction.

\begin{table}[t]
    \centering

    \providecommand{\compactrankcell}[2]{%
        \begingroup
        \setlength{\fboxsep}{0pt}%
        \colorbox{#1}{\makebox[24pt][r]{\strut #2}}%
        \endgroup
    }

    \begin{minipage}[t]{0.49\linewidth}
        \centering

        \caption{Object quality in generated scenes.}
        \label{tab:asset_quality}

        \scriptsize
        \setlength{\tabcolsep}{0pt}

        \begin{tabular*}{\linewidth}{@{\extracolsep{\fill}}lrrrrr@{}}
            \toprule
            Method
            & Align.{\footnotesize$\uparrow$}
            & Plaus.{\footnotesize$\uparrow$}
            & T-G.{\footnotesize$\uparrow$}
            & Text.{\footnotesize$\uparrow$}
            & Geo.{\footnotesize$\uparrow$} \\
            \midrule

            SceneCode
            & \compactrankcell{rankSecond}{1044.5}
            & \compactrankcell{rankThird}{939.4}
            & \compactrankcell{rankThird}{867.4}
            & \compactrankcell{rankSecond}{1186.1}
            & \compactrankcell{rankThird}{952.8} \\

            Code as Room
            & 890.3
            & 832.9
            & 789.0
            & \compactrankcell{rankThird}{1106.2}
            & 905.8 \\

            GPT-6 Astra agent
            & \compactrankcell{rankThird}{1025.2}
            & \compactrankcell{rankSecond}{1033.7}
            & \compactrankcell{rankSecond}{1036.2}
            & 1037.2
            & \compactrankcell{rankSecond}{1046.3} \\

            DS-V4.1-Flash agent
            & 805.8
            & 863.0
            & 810.5
            & 778.5
            & 825.9 \\

            VibeArena
            & \compactrankcell{rankFirst}{\textbf{1192.6}}
            & \compactrankcell{rankFirst}{\textbf{1170.7}}
            & \compactrankcell{rankFirst}{\textbf{1219.5}}
            & \compactrankcell{rankFirst}{\textbf{1250.6}}
            & \compactrankcell{rankFirst}{\textbf{1170.1}} \\

            \bottomrule
        \end{tabular*}

    \end{minipage}\hfill%
    \begin{minipage}[t]{0.49\linewidth}
        \centering

        \caption{Physical stability. Rates are percentages;
        average shift is in centimeters.}
        \label{tab:interaction_worlds}

        \scriptsize
        \setlength{\tabcolsep}{0pt}

        \begin{tabular*}{\linewidth}{@{\extracolsep{\fill}}lrrrr@{}}
            \toprule
            Method
            & Stab.{\footnotesize$\uparrow$}
            & \textgreater0.1 m{\footnotesize$\downarrow$}
            & \textgreater0.01 m{\footnotesize$\downarrow$}
            & Avg. shift (cm){\footnotesize$\downarrow$} \\
            \midrule

            SceneSmith
            & \compactrankcell{rankSecond}{99.1}
            & \compactrankcell{rankThird}{2.7}
            & \compactrankcell{rankThird}{2.7}
            & 0.4900 \\

            SAGE
            & 96.7
            & 3.3
            & 4.9
            & \compactrankcell{rankThird}{0.3572} \\

            SceneCode
            & \compactrankcell{rankThird}{97.2}
            & \compactrankcell{rankSecond}{1.6}
            & \compactrankcell{rankSecond}{2.4}
            & \compactrankcell{rankSecond}{0.2772} \\

            VibeArena
            & \compactrankcell{rankFirst}{\textbf{100.0}}
            & \compactrankcell{rankFirst}{\textbf{0.0}}
            & \compactrankcell{rankFirst}{\textbf{1.5}}
            & \compactrankcell{rankFirst}{\textbf{0.1180}} \\

            \bottomrule
        \end{tabular*}

    \end{minipage}
\end{table}

\subsection{Ablation and Analysis}
\label{sec:exp_revision}
\label{sec:exp_ablation}

\begin{wraptable}{R}{0.52\linewidth}
    \centering

    \caption{Construction, self-evolution, knowledge, and
    experience-consolidation ablations. All values are percentages.}
    \label{tab:revision}
    \label{tab:consolidation_ablation}

    \scriptsize
    \setlength{\tabcolsep}{2.5pt}
    \renewcommand{\arraystretch}{0.90}

    \begin{tabular}{@{}lrrrrr@{}}
        \toprule
        Variant
        & OOR{\footnotesize$\uparrow$}
        & OAR{\footnotesize$\uparrow$}
        & ACC{\footnotesize$\uparrow$}
        & COL{\footnotesize$\downarrow$}
        & SR{\footnotesize$\uparrow$} \\
        \midrule

        \multicolumn{6}{@{}l}{\textit{Construction components}} \\
        VibeArena (initial) 
        & 51.4 & 86.8 & 94.2 & 2.8 & 67.2 \\
        W/o hierarchical IRs
        & 38.6 & 74.2 & 88.4 & 6.4 & 54.4 \\
        W/o scene context
        & 42.8 & 82.6 & 86.1 & 5.2 & 58.4 \\
        W/o realization maps
        & 46.2 & 84.1 & 89.4 & 4.6 & 60.0 \\
        W/o execution revision
        & 47.8 & 85.2 & 84.6 & 8.8 & 51.2 \\
        \midrule

        \multicolumn{6}{@{}l}{\textit{Sources of self-evolution}} \\
        VibeArena (initial) 
        & 51.4 & 86.8 & 94.2 & 2.8 & 67.2 \\
        Knowledge only
        & 54.2 & 89.6 & 94.8 & 2.4 & 69.6 \\
        Harness only
        & 52.8 & 87.9 & 95.7 & 2.0 & 71.2 \\
        Full evolution
        & 56.8 & 91.2 & 96.4 & 1.6 & 73.2 \\
        \midrule

        \multicolumn{6}{@{}l}{\textit{Experience representation}} \\
        VibeArena (initial) 
        & 51.4 & 86.8 & 94.2 & 2.8 & 67.2 \\
        Retrieved repair examples
        & 52.6 & 87.8 & 94.6 & 2.6 & 68.4 \\
        Plain repair summaries
        & 53.6 & 88.6 & 94.8 & 2.4 & 69.6 \\
        Conditional knowledge
        & 54.9 & 89.8 & 95.2 & 2.1 & 71.6 \\
        \midrule

          \multicolumn{6}{@{}l}{\textit{Experience consolidation}} \\
          VibeArena (evolved) 
          & 56.8 & 91.2 & 96.4 & 1.6 & 73.2 \\
          W/o individual updates
          & 55.9 & 90.5 & 95.9 & 1.8 & 72.1 \\
          W/o cross-scene confirmation
          & 55.4 & 90.1 & 95.6 & 2.0 & 71.5 \\
          W/o retirement
          & 56.2 & 90.8 & 96.1 & 1.7 & 72.6 \\

        \bottomrule
    \end{tabular}
\end{wraptable}

Tab.~\ref{tab:revision} reports the effects of construction components, self-evolution sources, experience representation, and experience consolidation.
Removing hierarchical IRs most strongly harms relation-sensitive scene metrics, consistent with the role of staged planning in preserving spatial constraints.
Removing execution-guided revision causes the largest loss in interaction success and a marked increase in collisions; scene context and realization mappings also matter for interaction, as they connect object construction and failure diagnosis to the surroundings.

Harness updates improve accessibility, collision rate, and diagnostic task success, while knowledge updates yield larger gains in spatial relations.
Across the five evolution runs, the harness accepts 12 of 30 candidate policies, primarily affecting validation order and repair routing; Appendix Tab.~\ref{tab:harness_statistics} summarizes their use and outcomes.
Full evolution leads across the reported metrics, supporting their complementary roles.
The experience-representation ablation evaluates the downstream utility of explicit applicability conditions under matched retrieval and a fixed harness.
Plain repair summaries improve on retrieved examples.
Under matched retrieval and context budgets, conditional knowledge achieves the highest scores among the compared experience representations.
The consolidation ablation shows that cross-scene confirmation helps prevent scene-specific fixes from becoming general knowledge, while individual updates and retirement support incremental adaptation and removal of stale experience.

\subsection{Downstream Embodied Task Evaluation}
\label{sec:exp_policy}

\begin{figure}[!htbp]
    \centering
    \begin{minipage}[c]{0.46\textwidth}
        \centering
        \newcommand{\taskrankcell}[2]{\begingroup\setlength{\fboxsep}{0pt}\colorbox{#1}{\makebox[24pt][c]{\strut #2}}\endgroup}
        \makeatletter\def\@captype{table}\makeatother
        \caption{Task success (\%).}
        \label{tab:policy}
        \scriptsize
        \setlength{\tabcolsep}{2pt}
        \begin{tabular*}{\linewidth}{@{\extracolsep{\fill}}lccc@{}}
            \toprule
            Generator & Pick-place {\footnotesize$\uparrow$} & Open/retr. {\footnotesize$\uparrow$} & Mobile {\footnotesize$\uparrow$} \\
            \midrule
            SceneSmith & 34.0 & 22.3 & 27.3 \\
            SAGE & \taskrankcell{rankThird}{47.0} & \taskrankcell{rankThird}{31.3} & \taskrankcell{rankThird}{40.7} \\
            SceneCode & 37.0 & \taskrankcell{rankThird}{31.3} & 29.0 \\
            VibeArena (initial) & \taskrankcell{rankSecond}{50.3} & \taskrankcell{rankSecond}{40.0} & \taskrankcell{rankSecond}{43.0} \\
            VibeArena (evolved) & \taskrankcell{rankFirst}{\textbf{60.7}} & \taskrankcell{rankFirst}{\textbf{53.0}} & \taskrankcell{rankFirst}{\textbf{51.0}} \\
            \bottomrule
        \end{tabular*}
    \end{minipage}\hfill
    \begin{minipage}[c]{0.52\textwidth}
        \centering
        \includegraphics[width=\linewidth]{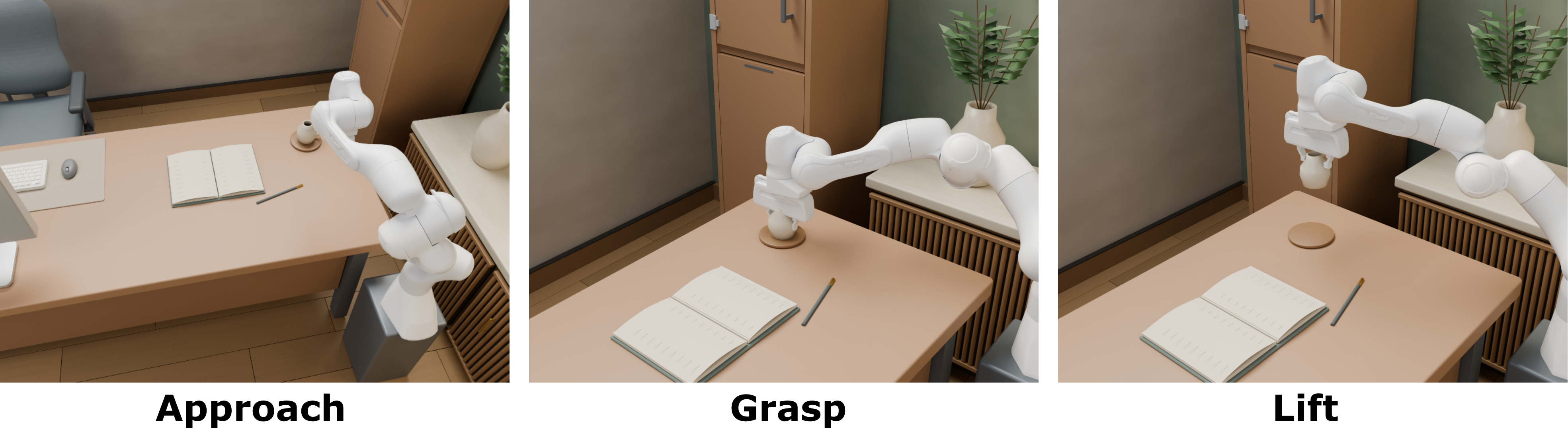}
        \makeatletter\def\@captype{figure}\makeatother
        \caption{Example Panda cup manipulation in a generated world.}
        \label{fig:panda_cup_execution}
    \end{minipage}
    
\end{figure}

\paragraph{Embodied task execution.}
We test pick-and-place, opening/retrieval, and mobile manipulation in worlds.
A shared controller runs ten seeded trials for each of 30 SceneEval requests in Isaac Gym; Appendix~\ref{app:downstream_policy} gives the protocol.
Fig.~\ref{fig:panda_cup_execution} shows a separate Genesis trace replayed in Blender.

VibeArena achieves higher success rates across the three task families (Tab.~\ref{tab:policy}).
Fig.~\ref{fig:panda_cup_execution} illustrates one execution, while Tab.~\ref{tab:revision} examines the effects of construction and revision components.

\subsection[Cross-Harness Self-Evolution]{Cross-Harness Self-Evolution}
\label{sec:exp_cross_harness}

We run GPT-6 Astra and DeepSeek-V4.1-Flash directly under the Codex harness. The earlier general-agent baselines use a separate tool-use setup (Appendix~\mbox{\ref{app:implementation}}). Both agents apply VibeArena's self-evolution design to 135 SceneSmith and Function-Room descriptions over eight rounds. We test on held-out SceneEval-30 before evolution and after rounds 4 and 8.

\begin{table}[!htbp]
    \centering
    \caption[SceneEval-30 scores under the Codex harness]{SceneEval-30 scores (\%) at three checkpoints under the Codex harness.}
    \label{tab:cross_harness_evolution}
    \footnotesize
    \renewcommand{\arraystretch}{0.9}
    \colorbox{white}{%
    \begin{tabular*}{\dimexpr\linewidth-2\fboxsep\relax}{@{\extracolsep{\fill}}lrrrrrrrr@{}}
        \toprule
         & \multicolumn{4}{c}{GPT-6 Astra} & \multicolumn{4}{c}{DeepSeek-V4.1-Flash} \\
        \cmidrule(lr){2-5}\cmidrule(l){6-9}
        Checkpoint & OOR $\uparrow$ & OAR $\uparrow$ & ACC $\uparrow$ & COL $\downarrow$
                   & OOR $\uparrow$ & OAR $\uparrow$ & ACC $\uparrow$ & COL $\downarrow$ \\
        \midrule
        Before  & 30.6 & 62.7 & 68.1 & 20.8 & 27.3 & 57.9 & 63.8 & 24.1 \\
        Round 4 & 32.4 & 64.2 & 68.8 & 18.6 & 28.7 & 59.1 & 64.3 & 22.3 \\
        Round 8 & 34.1 & 65.8 & 69.7 & 17.2 & 30.2 & 60.5 & 65.1 & 21.0 \\
        \bottomrule
    \end{tabular*}}
\end{table}

Both models improve on all four metrics, showing that learning from past builds and tests is a natural and effective strategy for executable 3D world generation across harnesses. VibeArena gains more on OOR, OAR, and ACC, consistent with the benefit of carrying spatial constraints from planning into object generation (Tab.~\mbox{\ref{tab:revision}}). Codex's larger collision reductions may reflect easier local layout repairs and VibeArena's low initial collision rate of 2.8\% (Tab.~\mbox{\ref{tab:scene_generation}}).

\section{Conclusion}
\label{sec:conclusion}

VibeArena builds executable 3D worlds by linking scene layout, articulated objects, physical properties, and tasks in a shared program. Execution feedback guides world repair and yields reusable construction knowledge and agent harness policies. Evolution improves scene quality on SceneEval and embodied task success. Tests assess object quality and stability, while ablations show the contributions of hierarchical construction, execution-guided revision, and reusable experience.

\paragraph{\textit{Limitations and future directions.}} VibeArena takes a step toward world generators that accumulate and reuse construction experience. Building on its local rules and templates, future work can explore compositional knowledge across mechanisms and construction routines learned from longer interaction sequences.

\clearpage
\subsection*{AI use statement}

Generative AI assisted with language editing, LaTeX preparation, literature collection, and discussion of the manuscript's content. The authors designed the method and experiments, ran the evaluations, verified all measurements and claims, and take responsibility for the manuscript.

\subsection*{Ethics statement}

VibeArena generates diverse worlds and evaluates robot behavior in simulation. Generated scenes may contain unsafe layouts or physical configurations and require validation before use with real robots. Third-party datasets and assets will be shared only where their licenses permit.

\subsection*{Reproducibility statement}

Section~\ref{sec:method} describes world construction and self-evolution; 
Appendix~\ref{app:method} provides implementation details. 
Appendix~\mbox{\ref{app:core_prompts}} gives the agent prompts. Appendix~\mbox{\ref{app:harness}} describes policy proposal and validation.
Appendix~\ref{app:experiments} specifies datasets, baselines, metrics, trial design, and success criteria. 
Scenes in GLB for the visualized worlds are provided in the supplementary material.
The three datasets used in this paper---SceneSmith, Function-Room, and SceneEval---are all publicly available.

\clearpage
\appendix

\section*{Appendix Contents}
\begingroup
\setlength{\parindent}{0pt}
\setlength{\parskip}{2pt}
\newcommand{\appendixcontentsentry}[3]{%
    \noindent\hspace*{#1}%
    \hyperref[#2]{\makebox[3.2em][l]{\ref*{#2}}#3\dotfill\pageref*{#2}}\par
}
\newcommand{\appendixcontentssection}[2]{%
    \par%
    {\bfseries\appendixcontentsentry{0em}{#1}{#2}}%
}
\appendixcontentssection{app:method}{Supplementary Method Details}
\appendixcontentsentry{1em}{app:construction}{World Representation and Construction}
\appendixcontentsentry{1em}{app:revision}{Finding Failures and Revising Worlds}
\appendixcontentsentry{1em}{app:knowledge}{Learning and Updating Construction Knowledge}
\appendixcontentsentry{1em}{app:harness}{Learning When to Check and Repair}
\appendixcontentsentry{1em}{sec:evolution_protocol}{Experience Persistence and Evaluation}
\appendixcontentsentry{1em}{app:interpretable_evolution}{Interpretable Revisions and Self-Evolution Records}

\appendixcontentssection{app:core_prompts}{Inference Prompts}
\appendixcontentsentry{1em}{app:planning_prompts}{Architect Agent}
\appendixcontentsentry{1em}{app:construction_prompts}{World Structure and Object Generation}
\appendixcontentsentry{1em}{app:operation_prompts}{Operations and Tasks}
\appendixcontentsentry{1em}{app:execution_prompts}{Execution Conditions and Simulator Primitives}
\appendixcontentsentry{1em}{app:revision_prompts}{Reflect and Revise}

\appendixcontentssection{app:related_world_systems}{Comparison with Related World-Generation Systems}

\appendixcontentssection{app:experiments}{Supplementary Experimental Details}
\appendixcontentsentry{1em}{app:implementation}{Implementation Details}
\appendixcontentsentry{1em}{app:result_sources}{Baseline Result Sources and Evaluation Protocols}
\appendixcontentsentry{1em}{app:object_evaluation}{Object-Level Evaluation}
\appendixcontentsentry{1em}{app:physical_stability}{Physical Stability Evaluation}
\appendixcontentsentry{1em}{app:downstream_policy}{Downstream Fixed-Controller Evaluation}
\appendixcontentsentry{1em}{app:evolution_protocol}{Self-Evolution Evaluation Protocol}
\appendixcontentsentry{1em}{app:ablation_protocol}{Ablation Protocols}
\appendixcontentsentry{1em}{app:object_attribution}{Controlled Object-Level Attribution}
\appendixcontentsentry{1em}{app:consolidation}{Experience Consolidation and Ablation}
\appendixcontentsentry{1em}{app:qualitative_views}{Additional Qualitative Results}

\appendixcontentssection{app:execution_details}{Retrieval, Robot Execution, and Evaluation Details}
\appendixcontentsentry{1em}{app:execution_details_retrieval}{Retrieved Experience and the Prose Control}
\appendixcontentsentry{1em}{app:execution_details_genesis}{How the Robot Executes a Task in Genesis}
\appendixcontentsentry{1em}{app:execution_details_tasks}{Downstream Task Specifications}
\appendixcontentsentry{1em}{app:execution_details_trace}{Diagnosing and Revalidating a Repair}
\appendixcontentsentry{1em}{app:execution_details_statistics}{Paired Results and Trial Accounting}
\endgroup
\clearpage

\section{Supplementary Method Details}
\label{app:method}

\begin{enumerate}
    \renewcommand{\labelenumi}{\arabic{enumi})}
    \setlength{\itemsep}{2pt}
    \setlength{\parsep}{0pt}
    \item \mbox{\textbf{Plan the world.}} Choose what the embodied agent should practice. Use its current abilities and the scene request to plan the objects, their arrangement, and the space needed for interaction.
    \item \mbox{\textbf{Build the scene.}} Generate the objects, place them in the scene, and set their physical properties. Prepare the world for the simulator \mbox{(\ref{app:construction})}.
    \item \mbox{\textbf{Run and fix.}} Run the task in the simulator. Use the results to find what failed, make a local change, and test it on the same task \mbox{(\ref{app:revision})}.
    \item \mbox{\textbf{Learn from repairs.}} Save rules from repairs that pass validation \mbox{(\ref{app:knowledge})}. Look for patterns across runs and test new ways to order checks and repairs on separate scenes \mbox{(\ref{app:harness})}.
    \item \mbox{\textbf{Reuse what works.}} Apply the accepted rules and schedules when building new scenes \mbox{(\ref{sec:evolution_protocol})}. Appendix~\mbox{\ref{app:interpretable_evolution}} shows recorded examples.
\end{enumerate}

\subsection{World Representation and Construction}
\label{app:construction}

\paragraph{\texorpdfstring{Architect agent.}{Architect agent.}}
The Architect agent plans the world using rules for the scene type and the embodied agent's capabilities and limits. Appendix~\mbox{\ref{app:planning_prompts}} gives its prompts.

\paragraph{\texorpdfstring{World program.}{World program.}}
An embodied task depends on both how objects are built and where they are placed.
VibeArena stores the world in \emph{ArenaProgram}, the editable program \mbox{$P_t$} that links scene layout, object geometry and articulation, physical properties, operations, and tasks.
Keeping these details together helps VibeArena trace execution failures to the parts of the world it needs to revise.

\paragraph{\texorpdfstring{Hierarchical intermediate representations.}{Hierarchical intermediate representations.}}
The Architect agent sets \emph{Interaction Requirements} and \emph{World Intent} together. The first defines the actions the embodied agent must be able to perform. The second specifies the objects and space those actions need. In the \emph{World Structure} layer, the layout plan groups objects by area and leaves room for the embodied agent to move and use them.

The construction agents use this plan to fill \emph{ArenaProgram} with the scene, objects, and physical settings. Tab.~\mbox{\ref{tab:arena_program_example}} shows these records for an office scene. Appendices~\mbox{\ref{app:planning_prompts}} and~\mbox{\ref{app:construction_prompts}} give the planning and construction prompts.

\paragraph{\texorpdfstring{From program to simulation.}{From program to simulation.}}
Object synthesis generates modeling code for geometry, materials, semantic parts, and articulated mechanisms.
Compiler feedback and rendered observations guide bounded revisions of the generated assets.
Physical configuration assigns contact parameters and joint dynamics. Collision geometry determines the distribution of link masses, centers of mass, and inertia.
VibeArena records the generated shapes and joints in the world program. It uses the same IDs to match the program's objects, parts, and joints to those in the simulator.

\paragraph{Program edits and simulator state.}
Robot execution changes the simulator state without necessarily changing the program.
Opening a door updates its runtime joint state; revising the door's joint specification changes the world program.
Accepted program patches preserve protected interaction requirements and task semantics.
Derived assets are regenerated or reused according to their dependencies.
Accepted programs, patches, and validation evidence are stored together so that later execution starts from a consistent construction state.

\paragraph{\texorpdfstring{Office scene example.}{Office scene example.}}
We follow one cabinet from the office in the third comparison group of Fig.~\mbox{\ref{fig:scene_comparison}}.

\begin{enumerate}
    \renewcommand{\labelenumi}{\arabic{enumi})}
    \setlength{\itemsep}{2pt}
    \setlength{\parsep}{0pt}
    \item \mbox{\textbf{Natural-language input.}} ``A private office with a desk and office chair, a shelf with books against the wall, and two guest chairs facing the desk.''
    \item \mbox{\textbf{Planning.}} The Architect agent turns the request into structured planning records. The \emph{Interaction Requirements} call for the embodied agent to approach the cabinet and open its upper door. \emph{World Intent} specifies what the Arena can contain, including the requested office furniture and any other objects needed for the interaction. It also calls for space around moving parts. The layout plan in \emph{World Structure} groups and arranges the objects in the room.
    \item \mbox{\textbf{Construction.}} The construction agents use the layout plan to fill \emph{ArenaProgram}, a Python dataclass saved as JSON. The cabinet's ID identifies it across the scene, object, physics, and task records.
    \item \mbox{\textbf{What the program stores for the cabinet.}} Tab.~\mbox{\ref{tab:arena_program_example}} gives the values. We checked the operation and task records and confirmed that their IDs match the generated model.
\end{enumerate}

\begin{table}[!htbp]
    \centering
    \caption{ArenaProgram example values from the office scene. See the class definition in the supplementary \emph{CODE\_EXAMPLES.md}.}
    \label{tab:arena_program_example}
    \examplebox{%
\begin{tabular}{@{}p{0.10\linewidth}@{\hspace{0.015\linewidth}}p{0.23\linewidth}@{\hspace{0.015\linewidth}}p{0.64\linewidth}@{}}
\toprule
\textbf{Symbol} & \textbf{Data type} & \textbf{Example value} \\
\midrule
$S$ & SceneSpec & \raggedright Places storage\_cabinet at $(4.14,\,3.1,\,0.0)$\,m. \tabularnewline
$O$ & ObjectSpec list & \raggedright The revolute joint upper\_door\_swing moves upper\_door. \tabularnewline
$\Phi$ & PhysicsSpec list & \raggedright Records a damping value of $0.2$ for the upper door joint. \tabularnewline
$U$ & OperationSpec list & \raggedright inspect\_storage\_cabinet\_rest\_state calls observe\_joint. \tabularnewline
$T$ & TaskSpec list & \raggedright Uses that operation to check for a neutral angle ($0\pm0.02$\,rad) and no robot contact or collision. \tabularnewline
$\mathcal R$ & Realization mappings & \raggedright Links the clearance requirement to cabinet\_local\_access\_01 and its object and scene decisions. \tabularnewline
$\mathcal B$ & Build dependencies & \raggedright Editing the object specification invalidates the generated asset. \tabularnewline
\bottomrule
\end{tabular}
    }
\end{table}

\paragraph{\texorpdfstring{Realization mappings $\mathcal R$.}{Realization mappings R.}}
A realization map links a requirement to the decisions and parts that meet it. For the office cabinet, it links the clearance requirement to the upper door and the layout choice that leaves room for it to swing. If the door cannot open, those links show VibeArena what to inspect. The system checks the links against known requirement, object, and part IDs.

\paragraph{\texorpdfstring{Build dependencies $\mathcal B$.}{Build dependencies B.}}
Build dependencies record the inputs used to generate each 3D model. Moving the cabinet changes its placement in the scene, so VibeArena can reuse its model. Changing the door's shape changes an input used to build that model, so VibeArena rebuilds it. The revised world then goes through execution, visual, and physical checks.

\subsection{\texorpdfstring{Finding Failures and Revising Worlds}{Finding Failures and Revising Worlds}}
\label{app:revision}

\paragraph{Execution evidence and diagnostic records.}
After each run, VibeArena records the task trace, simulator state, visual observations, geometry checks, and reports on how physical properties were applied. It saves these records with the program version.
Detected gaps reference the affected requirements, decisions, entities, and parts wherever those relationships are available.
Appendix~\mbox{\ref{app:revision_prompts}} shows the prompts that use this evidence to propose revisions.

Each repair issue maintains competing explanations at the implementation, object, scene, and physics layers.
An explanation records the proposed failure mechanism and intervention layer, supporting and contradicting evidence, missing observations, and an inspection or probe that could distinguish it from alternatives.
Its status is \emph{undetermined}, \emph{supported}, or \emph{refuted}.

Model-generated explanations remain hypotheses until supported by execution evidence; ambiguous observations preserve multiple alternatives.

Diagnostic records are bound to the world-program version and grounded asset identities; after a relevant construction change, diagnosis uses evidence from the new state.

\paragraph{Static and runtime inspection.}
Diagnosis first uses existing verifier outputs and observations.
An explicit specification violation can directly support a corresponding intervention.

When no executable world is available, static inspection examines the world program, generated source, interface constraints, and existing geometry reports.
With an instantiated world, read-only inspection can query entity poses, joint states, contacts, asset bounds, and physical bindings.

Unavailable model or rendering services block the affected operation.

\paragraph{Controlled probes.}
A controlled probe specifies the hypothesis under examination, one intervention factor, and an expected observation.
The implemented interventions temporarily change an entity pose or an object's joint state.

Control and treatment executions restore the same runtime snapshot for each task, seed, and rollout.
The original runtime state is restored after the probe, including when an exception occurs.
The diagnostic intervention therefore remains separate from an accepted world revision.

At least two matched pairs with consistent outcome direction and verifiable program and asset identities are required to support or refute the tested intervention direction.
Insufficient or conflicting observations leave the explanation undetermined.

Probe traces remain diagnostic records and are excluded from formal task-success evidence.

\paragraph{Revision candidates across construction layers.}
Revision can operate at four construction levels.
Implementation repair changes generated asset code while preserving the declared object specification and interfaces.
Object-level revision changes the specified structure.
Scene-level revision changes placements or spatial relations.
Physics-level revision changes permitted physical parameters.

The intervention level is selected according to evidence.
A scene-level obstruction can motivate a placement candidate directly.
Repeated implementation failures motivate further diagnosis unless evidence supports a broader intervention.

An undetermined explanation may motivate an experimental candidate with an expected observation.

A single world reasoner generates formal revision patches from the accepted program, diagnostic hypotheses, dependency context, attempted interventions, and remaining budget.
Candidates compared in one round share the same parent program:
\begin{equation}
    P_t^{(j)} = \operatorname{Apply}(P_t,\Delta_t^{(j)}).
\end{equation}

The verifier checks changed fields and entities against the permitted intervention scope, including justified dependencies.

Requirement-grounded repair may add missing interaction structure but must preserve task objectives, success predicates, and protected safety conditions.

\paragraph{Candidate validation and selection.}
Each candidate is compiled and executed independently against the accepted parent world.
Acceptance requires valid construction and execution, preserved task intent and safety, resolution of the target issue, and no new detected gaps or protected-task regressions.
Among eligible candidates, selection minimizes changed fields and rebuilding scope, using construction-rule verdicts to break ties.
Only the selected, validated patch is committed; otherwise the parent world remains unchanged.

\paragraph{Diagnosis and search budget.}
A persistent work budget and per-issue retry limits bound diagnosis and revision, including failed attempts.
Search stops after resolution, budget exhaustion, repeated interventions, or blocked progress; token usage and elapsed time are recorded separately.

\newpage
\subsection{\texorpdfstring{Learning and Updating Construction Knowledge}{Learning and Updating Construction Knowledge}}
\label{app:knowledge}

VibeArena saves two kinds of construction knowledge. Templates record successful ways to build objects. Rules record when a repair can guide construction in another scene.
A successful world can provide a template, whereas rule induction requires an accepted before/after revision pair, relevant diagnosis, and complete successful validation.
This preserves the link between a construction change and its measured outcome.

\paragraph{Rule representation and induction.}
A rule binds a mechanism and a related object through semantic roles, joint type and axis, explicit relations, and requirement references.
Each rule binds one unambiguous revolute or prismatic mechanism to its related object.
It measures the related object's displacement in the joint's local frame normalized by mechanism scale, relative size, joint range, and the required joint target fraction when explicitly available.
This removes dependence on world-specific entity names and absolute coordinates while retaining structural context.
Ambiguous joints, missing dimensions, or incompatible requirement bindings produce an unknown result.

A rule combines interval predicates over these features into alternative admissible clauses and explicit exclusions.
Its versioned record retains source programs, requirements, changed features, supporting validations, counterexamples, and uncertain outcomes.
Induction is deterministic: it selects measured features changed by the accepted revision and places interval boundaries between their old and validated values, retaining the other measured conditions.
The resulting rule remains a candidate empirical condition.
For illustration, a repaired cabinet with a formerly blocked door can yield a candidate condition on the neighboring object's joint-local clearance; a later cabinet must match the mechanism and spatial roles before the condition is considered.

\paragraph{Testing and revising the conditions.}
During exploration, the system proposes bounded changes to measured factors near a rule's boundary.
A heuristic prioritizes nearby bounds and shared requirements; a random-order alternative uses the same proposal pool and budget.
Each proposal enters the existing world-revision path.
The sole patch producer generates the edit, and scope checks enforce the declared factor change while protecting unrelated construction fields.
Structural edits regenerate affected assets before full validation.

Independent evidence determines the rule update.
A formally feasible instance outside the current conditions adds an alternative clause.
A compiler-supported violation adds an exclusion at the measured configuration.
Contradictory feasibility evidence can withdraw the rule; rule testing refines its recorded validity scope.

\paragraph{Reuse in subsequent worlds.}
Before concrete objects exist, retrieved rules provide provisional role guidance to layout and staged synthesis.
Once the program is available, deterministic binding checks structural compatibility and evaluates each predicate as satisfied, violated, or unknown.
Compatible conditions enter object generation and repair context.
Missing or conflicting evidence causes abstention.
Rule verdicts never replace formal validation: among otherwise equivalent eligible repair candidates, fewer rule violations provide only a final preference after modification and rebuilding costs.
New accepted revisions can in turn supply additional construction knowledge.

\paragraph{Successful construction templates.}
Experience is extracted only from worlds with complete successful task evidence and safety, visual, and physical validation.
Objects with explicit requirement mappings are eligible for experience extraction.

A construction record contains applicable requirement categories and structural conditions, recorded construction problems where available, a validated construction template, and verification provenance.
Templates retain dimensionless part proportions, joint types, and selected relative spatial relationships.
World-specific entity identifiers and absolute coordinates are excluded from the reusable template, while source information remains in its provenance.

Extraction is deterministic.
Duplicate templates share supporting provenance, while distinct templates remain separate conditional alternatives.
Each template records a construction validated under its source conditions.

\paragraph{Template retrieval.}
For object generation or repair in a subsequent world, deterministic retrieval matches semantic tags, part counts, and joint types.
At most three relevant records enter the existing generation context.

Current object requirements take precedence over retrieved examples.
The generated result contributes additional experience after passing the same construction and execution checks.

Template experience enters object synthesis and revision.
It changes the contextual guidance available to the generator while leaving the high-level planning procedure, DSL, intermediate representations, and generation-model parameters fixed.

\subsection{\texorpdfstring{Learning When to Check and Repair}{Learning When to Check and Repair}}
\label{app:harness}

Repeated runs show when a check could catch a problem earlier or when another repair is worth trying. VibeArena records these scheduling choices as harness policies.
An agent harness policy maps a bounded context (stage, issue class, available evidence, previous failed attempts, and remaining budget) to an existing scheduling action.
Actions can reorder mandatory checks, invoke the deterministic layout checker before asset generation, request an existing inspection, prioritize a supported repair layer, limit local retries, or stop unresolved work.
Policies change scheduling only; requirements and validators remain fixed.

\paragraph{Proposing scheduling changes.}
An adaptive run records controller outcomes, formal world-validation results, and costs, including failed calls.
The deterministic proposer derives trigger thresholds and retry caps from effective repair sequences in at least two distinct, formally successful exploration inputs.
For example, repeated geometry failures resolved through supported scene revisions can motivate checking layout earlier.

\paragraph{Independent paired validation.}
Policy activation uses a matched comparison against the current schedule on two to four held-out learning inputs, with fixed tasks, validators, construction knowledge, and budgets.
Both schedules must pass formal validation on every input.
For the measured cost vector $c=(n_{\mathrm{calls}},n_{\mathrm{tokens}},t)$, acceptance requires
\begin{equation}
c_{i,k}^{\mathrm{candidate}} \leq c_{i,k}^{\mathrm{current}}
\quad \text{for every input }i\text{ and cost component }k,
\end{equation}
with a strict improvement in at least one component on one input.
Accepted policy versions can govern later worlds, but remain fixed within each world-construction run.
The harness-only row of Tab.~\ref{tab:revision} separately measures its effect on evaluation inputs with policy updates disabled during testing.

\subsection{Experience Persistence and Evaluation}
\label{sec:evolution_protocol}

Construction knowledge and agent harness policies have separate histories, versions, and immutable snapshots.
Exploration can accumulate construction rules, perform bounded boundary tests, and propose agent harness policies.
Policy activation follows the paired procedure in Appendix~\ref{app:harness}.
Evaluation uses frozen experience snapshots; spatial challenge adjustment is used only during exploration.

Within exploration, an optional spatial challenge mechanism can revisit previously validated configurations after repeated task outcomes.
Self-evolution changes world programs, construction knowledge, and harness policies while keeping generation-model parameters and the embodied controller fixed.

\paragraph{Spatial configuration revisits.}
After repeated task outcomes, challenge adjustment can select another previously feasible spatial configuration.
The selected placements preserve task semantics, object structures, and physical parameters and pass the standard patch and validation pipeline.

\subsection{\texorpdfstring{Interpretable Revisions and Self-Evolution Records}{Interpretable Revisions and Self-Evolution Records}}
\label{app:interpretable_evolution}

Tab.~\mbox{\ref{tab:observed_local_revisions}} shows what VibeArena changed in four recorded runs and what happened after each edit. For example, moving the throw in the living room reduced the number of recorded collisions from 29 to 0. The task still stopped at a separate observation check.

Tab.~\mbox{\ref{tab:evolution_record_mechanisms}} explains how experience guides later runs. VibeArena learns construction rules from repairs that pass validation and uses repeated repair patterns to decide when to check a world or try a repair. Tab.~\mbox{\ref{tab:evolution_audit_fields}} shows what VibeArena saves for each change, including the evidence behind it, where it applies, and how it was tested.

\par\noindent\begin{minipage}{\linewidth}
    \makeatletter\def\@captype{table}\makeatother
    \centering
    \caption{Recorded diagnoses and local revisions. Each case uses one rollout per version. Collision counts are trace entries and may include repeated geometry pairs.}
    \label{tab:observed_local_revisions}
    \examplebox{%
    \begin{tabular}{@{}p{0.12\linewidth}@{\hspace{0.018\linewidth}}p{0.25\linewidth}@{\hspace{0.018\linewidth}}p{0.30\linewidth}@{\hspace{0.018\linewidth}}p{0.276\linewidth}@{}}
    \toprule
    \textbf{Scene} & \textbf{Diagnosis} & \textbf{Revision} & \textbf{Recorded outcome} \\
    \midrule
    Bathroom & \raggedright The pose observation returned structured data. A text assertion stopped execution.
      & \raggedright Removed two redundant text assertions. Preserved the observation primitives, targets, scene, objects, and task conditions.
      & \raggedright The same inspection task changed from failure to success. \tabularnewline
    \addlinespace[2pt]
    Living room & \raggedright All recorded collisions involved linen\_throw and linen\_cushion\_set.
      & \raggedright Moved the throw from $(5.48,\,3.15,\,0.77)$ to $(6.10,\,3.25,\,0.76)$\,m. Preserved its support relation with the sofa.
      & \raggedright Collision entries fell from 29 to 0. The task still failed on a separate observation assertion. \tabularnewline
    \addlinespace[2pt]
    Home office & \raggedright The initial collision check returned structured data. A text assertion blocked the next step.
      & \raggedright Removed that assertion. Preserved the collision check and task conditions.
      & \raggedright Execution passed that step and failed at a later end-effector pose observation. \tabularnewline
    \addlinespace[2pt]
    Kitchen & \raggedright The program used panda\_hand. The robot exposed panda\_link7.
      & \raggedright Updated the end-effector link in the embodiment configuration and operation.
      & \raggedright The task still failed its initial-condition check. \tabularnewline
    \bottomrule
    \end{tabular}
    }
\end{minipage}\par

\noindent\begin{minipage}{\linewidth}
    \makeatletter\def\@captype{table}\makeatother
    \centering
    \caption{Implemented self-evolution mechanisms and their scope.}
    \label{tab:evolution_record_mechanisms}
    \examplebox{%
    \begin{tabular}{@{}p{0.17\linewidth}@{\hspace{0.02\linewidth}}p{0.36\linewidth}@{\hspace{0.02\linewidth}}p{0.43\linewidth}@{}}
    \toprule
    \textbf{Mechanism} & \textbf{Evidence and stored record} & \textbf{Subsequent use and validation} \\
    \midrule
    \raggedright Construction knowledge & \raggedright An accepted repair supplies measured changes in relative position, size, or joint motion. ConstructionKnowledge stores roles, joint type, feature intervals, and repair evidence.
      & \raggedright Retrieve matching rules to guide later construction or repair. Rule induction requires full success and safety checks after the repair. \tabularnewline
    \addlinespace[1pt]
    \raggedright Rule applicability & \raggedright Tests record support, counterexamples, excluded feature ranges, and unresolved evidence.
      & \raggedright Update the applicability conditions or withdraw conflicting rules. Return unknown when evidence is insufficient. \tabularnewline
    \addlinespace[1pt]
    \raggedright Harness scheduling & \raggedright Repeated successful repair sequences support a HarnessPolicy with a trigger, an action, and a retry limit.
      & \raggedright Change when an existing check or repair runs. Activation requires paired validation on inputs outside the proposal set. \tabularnewline
    \addlinespace[1pt]
    \raggedright Check ordering & \raggedright The layout and pre-asset stages support density\_first and layout\_check actions.
      & \raggedright Run existing layout checks earlier while retaining mandatory validation. The paired comparison measures any cost reduction. \tabularnewline
    \addlinespace[1pt]
    \raggedright Challenge adjustment & \raggedright Earlier successful configurations supply a trace and a feasibility witness for a spatial edit.
      & \raggedright Revisit a previously feasible layout during exploration and collect new diagnostic evidence with the same embodied controller. \tabularnewline
    \bottomrule
    \end{tabular}
    }
\end{minipage}\par

\par\noindent\begin{minipage}{\linewidth}
    \makeatletter\def\@captype{table}\makeatother
    \centering
    \caption{Fields used to inspect revisions, rules, and scheduling policies.}
    \label{tab:evolution_audit_fields}
    \examplebox{%
    \begin{tabular}{@{}p{0.21\linewidth}@{\hspace{0.02\linewidth}}p{0.41\linewidth}@{\hspace{0.02\linewidth}}p{0.34\linewidth}@{}}
    \toprule
    \textbf{Record} & \textbf{Fields} & \textbf{What they show} \\
    \midrule
    Program revision & \raggedright Target gap IDs, evidence references, and changed fields
      & \raggedright The failure addressed and the exact edit. \tabularnewline
    Construction rule & \raggedright Roles, requirement categories, constraints, and allowed fields
      & \raggedright The mechanism and requirements the rule applies to, and the edits it can guide. \tabularnewline
    Rule provenance & \raggedright Before and after digests, issue IDs, changed features, and asset identities
      & \raggedright The repair that supplied the rule and the conditions it changed. \tabularnewline
    Rule validity & \raggedright Support, counterexamples, exclusions, uncertain evidence, and lifecycle
      & \raggedright The conditions that passed, failed, or remain unresolved. \tabularnewline
    Harness policy & \raggedright Stage, condition, action, retry cap, sources, and validation
      & \raggedright When the schedule changes and which traces support the change. \tabularnewline
    Policy comparison & \raggedright Matched tasks and validation criteria, full success results, model calls, tokens, and elapsed time
      & \raggedright Whether both schedules passed and the proposed schedule reduced a measured cost. \tabularnewline
    \bottomrule
    \end{tabular}
    }
\end{minipage}\par

A harness policy is accepted only if both schedules pass full validation on every independent comparison input. No cost measure may increase on any input, and at least one must decrease. Tab.~\mbox{\ref{tab:observed_local_revisions}} reports individual repairs. Section~\mbox{\ref{sec:exp_ablation}} measures how construction rules and harness policies affect results across scenes.

\section{Inference Prompts}
\label{app:core_prompts}
\label{app:ir_inference_prompts}

These excerpts follow Fig.~\ref{fig:pipeline}. We have edited the wording for clarity and retained the original field names. Angle brackets mark values supplied at runtime.

\subsection{Architect Agent}
\label{app:planning_prompts}

The Architect agent uses \texttt{CapabilityChallenge} to record the \emph{Interaction Requirements} and \texttt{WorldIntent} to describe the \emph{World Intent}. It then produces a \texttt{LayoutPlan} for the spatial part of \emph{World Structure} (Appendix~\ref{app:construction}).

\begin{promptblock}{Interaction Requirements and World Intent}{Architect agent}
\promptrole{Input} Capability profile, domain configuration, style constraints, and source profile ID.
\promptrole{System}
\begin{lstlisting}[style=irprompt]
Choose one informative challenge at the limit of the agent's capabilities.
Derive a visually convincing, executable world that supports the challenge.
Return only these two records as strict JSON. Do not emit LayoutPlan,
ArenaProgram, ObjectSpec, coordinates, URDF, object code, or task programs.
\end{lstlisting}
\promptrole{Output keys}\quad\texttt{\{"capability\_challenge": \{\}, "world\_intent": \{\}\}}
\end{promptblock}

\begin{promptblock}{World Structure}{LayoutPlan}
\promptrole{Input} World description, requirements, capability context, domain policy, and source IDs. The indoor profile targets 25--30 complete assets.
\promptrole{System}
\begin{lstlisting}[style=irprompt]
Plan the spatial layout only. Specify extent, functional zones, connectivity,
circulation paths, support surfaces, and placement order of large objects.
Reserve workspace for interaction, clearance for moving parts throughout
their range of motion, and space for the robot to approach.
Exclude ArenaProgram, ObjectSpec, geometry, physics, operations, and tasks.
\end{lstlisting}
\end{promptblock}

\newpage
\subsection{World Structure and Object Generation}
\label{app:construction_prompts}

Construction agents use the validated layout to fill the scene, object, and physics fields of \texttt{ArenaProgram} (Table~\ref{tab:arena_program_fields}). Each of these three responses wraps the stage output as \texttt{\{"dsl\_json": "<serialized stage JSON>"\}}. After decoding \texttt{SceneSpec}, VibeArena builds the walls and floor in code.

\begin{promptblock}{Scene layout}{SceneSpec}
\promptrole{System}
\begin{lstlisting}[style=irprompt]
Return a complete SceneSpec in dsl_json. Set coordinate_frame,
spatial_extent, regions, free_space, embodiments, and concise metadata.
Keep placements=[], structures=[], relations=[], and constraints=[].
\end{lstlisting}
\promptrole{User}
\begin{lstlisting}[style=irprompt]
<world description>
Validated LayoutPlan (planning input only): <validated layout summary>
Context: <bounded capability, world, and domain context>
\end{lstlisting}
\end{promptblock}

\begin{promptblock}{Objects and placements}{ObjectSpec and PlacementSpec}
\promptrole{System}
\begin{lstlisting}[style=irprompt]
Return exactly {objects, placements} in dsl_json. Do not return a patch
or a complete ArenaProgram. For each entry in Articraft scene_assets,
attempt the specified object exactly once.
Use intent_id as object_id. During initial synthesis, set the asset-local
root transform (ObjectSpec.transform) to the identity. Store the absolute
world pose only in PlacementSpec.transform.
\end{lstlisting}
\promptrole{User}
\begin{lstlisting}[style=irprompt]
<world description and validated requirements>
Generate only functional group <group_id> with members <member_ids>.
Layout constraints: <layout projection for this functional group>
SceneSpec regions: <exact region IDs>
Current scene: <executable SceneSpec summary>
Read-only interfaces: <validated interfaces from earlier groups>
Existing placements: <validated placements from earlier groups>
\end{lstlisting}
\end{promptblock}

\begin{promptblock}{Object generation and repair}{Object agent}
\promptrole{Input} Object specification, scene context, construction knowledge, and Articraft SDK resources (Fig.~\ref{fig:object_generation}).
\promptrole{Generation}
\begin{lstlisting}[style=irprompt]
Use the supplied part IDs as link names in the generated asset.
Give each joint a stable semantic ID.
\end{lstlisting}
\promptrole{Repair}
\begin{lstlisting}[style=irprompt]
First re-evaluate the mechanism using compiler feedback and the results
of structural quality checks.
\end{lstlisting}
\end{promptblock}

\begin{promptblock}{Physical properties}{PhysicsSpec}
\promptrole{Input} Object IDs, semantics, fixed-body settings, parts, joints, and physical requirements.
\promptrole{System}
\begin{lstlisting}[style=irprompt]
Return exactly {physics} in dsl_json. Supply one PhysicsSpec for each
ObjectSpec ID and no other IDs. Each PhysicsProperty has exactly six keys:
value, confidence, source, evidence, supported, binding_status.
\end{lstlisting}
\end{promptblock}

\newpage
\subsection{Operations and Tasks}
\label{app:operation_prompts}

The user provides the scene, objects, embodiment, and physics from \texttt{ArenaProgram}. The following instructions define which operations the task planner can use during execution (Section~\ref{sec:revision}).

\begin{promptblock}{Defining executable operations}{System instructions}
\begin{lstlisting}[style=irprompt]
Validate operations before assigning them to tasks. Keep the scene, objects,
and physics fixed. All conditions must be verifiable at runtime.

Compose operations from registered simulator primitives. Do not use
OPEN, PICK, or PLACE as operation enums. For tasks that test access,
combine move_end_effector, observe_end_effector_pose, collision and
contact observations, and simulation steps. Use object_anchor references
for target positions.

Return only the requested stage. For joint output, use the schema below
without dsl_json. Keep all required keys, even when their values are empty.
\end{lstlisting}
\promptrole{Output schema}\quad\texttt{\{operations: [OperationSpec], tasks: [TaskSpec]\}}
\end{promptblock}

\begin{promptblock}{Exact record fields}{Operation and task schemas}
\begin{lstlisting}[style=irprompt]
OperationSpec
  operation_id, description, parameters, preconditions, program,
  observations, success_conditions, failure_conditions, metadata

OperationStep
  step_id, primitive, arguments, targets, preconditions,
  expected_observations, expected_state_transition, success_transition,
  failure_transition, max_attempts, timeout_steps, metadata

TaskSpec
  task_id, description, initial_conditions, goal_conditions, constraints,
  available_operations, success_conditions, failure_conditions,
  evaluation, difficulty, metadata

Condition
  condition_id, type, subject, relation, target, value, tolerance,
  subject_reference, target_reference, metadata
\end{lstlisting}
\end{promptblock}

\begin{promptblock}{Control flow and validation}{System instructions}
\begin{lstlisting}[style=irprompt]
Each OperationSpec needs a nonempty program. Use only registered formal-task
primitives: collision-aware embodiment or end-effector motion, Panda gripper
commands, simulation steps, and typed observations. Exclude probe-only direct
joint actuation and reset-only state changes from formal tasks.

Use valid target IDs and the exact arguments for each primitive. Put all
primitive inputs in arguments, never args. Use explicit forward transitions
and positive values for max_attempts and timeout_steps.

Set TaskSpec.available_operations to a nonempty array of valid operation IDs.
Set difficulty to a JSON number in [0, 1]. TaskSpec has no conditions field.
\end{lstlisting}
\end{promptblock}

\newpage
\subsection{Execution Conditions and Simulator Primitives}
\label{app:execution_prompts}

The following excerpts continue the system prompt from Appendix~\ref{app:operation_prompts}. In the office example (Table~\ref{tab:arena_program_example}), the task checks the upper door angle using \texttt{joint\_state} and requires both \texttt{contact} and \texttt{collision} to be \texttt{absent}.

\begin{promptblock}{Condition types and allowed relations}{Condition}
\begin{lstlisting}[style=irprompt]
pose                            equals, within
distance                        less_than, less_or_equal, greater_than,
                                greater_or_equal
contact, collision              present, absent
support, held                   present, absent
containment, region_membership  inside, outside
joint_state                     equals, within, less_than, greater_than

Use only these names. Reject aliases such as less_than_or_equal and
informal types such as clearance or accessibility. Supply runtime IDs
for subject and target. Set tolerance to a nonnegative number, or 0.0
when unused. For an embodiment link, use embodiment_id as the subject.
For an object anchor, use object_id as the target.
\end{lstlisting}
\end{promptblock}

\begin{promptblock}{Spatial references}{ReferenceArgument}
\promptrole{System} Use only \texttt{object\_anchor} or \texttt{embodiment\_link} with design or runtime resolution. Include all six keys and set unused fields to \texttt{null}. For an offset pose, specify an approach anchor. The reference has no \texttt{offset} field.
\promptrole{Object anchor}
\begin{lstlisting}[style=irprompt]
{"reference": {
  "reference_type": "object_anchor", "resolution": "runtime",
  "object_id": "<object>", "anchor_id": "<anchor>",
  "embodiment_id": null, "link_name": null
}}
\end{lstlisting}
\promptrole{Embodiment link}
\begin{lstlisting}[style=irprompt]
{"reference": {
  "reference_type": "embodiment_link", "resolution": "runtime",
  "object_id": null, "anchor_id": null,
  "embodiment_id": "<embodiment>", "link_name": "<link>"
}}
\end{lstlisting}
\end{promptblock}

\begin{promptblock}{Observations and primitive arguments}{OperationStep}
\begin{lstlisting}[style=irprompt]
Store observations and expected_observations as arrays of strings.
Place conditions only in preconditions, success_conditions,
failure_conditions, initial_conditions, goal_conditions, or constraints.
Use observe_held with the held condition. Require bilateral finger contact
and a stable relative transform. Proximity alone cannot establish a grasp.

Put runtime entity IDs in targets. Do not repeat them in arguments.
move_end_effector and observe_end_effector_pose each take one embodiment
ID as their sole target. Use link_name, never end_effector_link.
observe_collision and step_simulation take no targets. observe_contact
takes zero or one target and an optional with_entity argument.
\end{lstlisting}
\end{promptblock}

\newpage
\subsection{Reflect and Revise}
\label{app:revision_prompts}

The training-free world reasoner (\texttt{ArenaReasoner}) uses execution evidence to propose a local edit, request an inspection, or run a controlled probe (Section~\ref{sec:revision}, Appendix~\ref{app:revision}). By default, VibeArena requests three independent edit candidates. Each call returns one action.

\begin{promptblock}{Execution-guided revision}{World reasoner}
\promptrole{Input} Program summary, relevant records, detected gap, execution evidence, capability assessment, expert suggestions, and patch contract.
\promptrole{System}
\begin{lstlisting}[style=irprompt]
Return one HarnessAction encoded as JSON in dsl_json.

CONSTRUCT, EXPAND, MODIFY  Propose an edit using ArenaProgramPatch.
INSPECT                    Supply an InspectionPlan. Keep the program fixed.
PROBE                      Supply a ProbePlan. Change runtime state only
                           for the duration of the probe.

Only the world reasoner may produce an ArenaProgramPatch. Use the exact
patch fields. Preserve every protected task objective. Never weaken the
evaluation, remove success or collision predicates, reset the goal to the
current state, omit failed assets, or fabricate evidence.
\end{lstlisting}
\end{promptblock}

\section{Comparison with Related World-Generation Systems}
\label{app:related_world_systems}

Tab.~\ref{tab:related_world_systems} compares the mechanisms emphasized in recent systems for constructing and improving executable or interactive worlds; the corresponding papers are cited in Section~\ref{sec:related_work}.
The entries describe reported mechanisms, rather than asserting that a system lacks an unlisted capability.

\noindent\begin{minipage}{\linewidth}
    \centering
    \makeatletter\def\@captype{table}\makeatother
    \caption{Construction, feedback, and reusable experience in related world-generation systems.}
    \label{tab:related_world_systems}
    \footnotesize
    \setlength{\tabcolsep}{4pt}
    \renewcommand{\arraystretch}{1.15}
    \begin{tabular}{@{}p{0.22\linewidth}p{0.74\linewidth}@{}}
        \toprule
        System & Reported construction and experience mechanisms \\
        \midrule
        SceneSmith & Hierarchical scene generation combines a designer, critic, physical-property estimation, and mixed asset synthesis and retrieval. Agent memory supports iterative refinement within construction stages. \\
        SceneCode & Executable object programs undergo execution-guided repair. A registry links requests, programs, geometry, and simulation assets for traceable local editing. \\
        EmbodiedGen V2 & Simulation-ready assets, affordance annotations, and task-driven assembly share a world representation that preserves state across physics-validated edits. \\
        VibeWorlding & Multimodal agents use retrieval and editing tools with feasibility and intent verification. Agent capabilities improve through supervised and reinforcement-learning post-training. \\
        SimWorld Studio & UE5 code generation uses compiler, physics, and visual verification. Verifier feedback adds reusable tools and procedural skills; learner feedback guides curricula. \\
        VibeArena & ArenaProgram links task requirements, object mechanisms, and scene relations. Execution evidence guides targeted revisions; validated repairs yield conditional construction knowledge, while harness policies adjust inspection and repair scheduling. \\
        \bottomrule
    \end{tabular}
\end{minipage}

SimWorld Studio also learns across generation episodes, so the distinction is in the form of reusable experience: VibeArena stores measured applicability conditions over mechanism--scene relations and updates the construction harness.

\section{Supplementary Experimental Details}
\label{app:experiments}

\subsection{Implementation Details}
\label{app:implementation}
Scene-generation baselines include HSM, LayoutVLM, SceneWeaver, SceneSmith, SceneCode, Code as Room, SAGE, and FuncRoom-Agent; each evaluation uses its relevant comparison set.
The general-purpose agents use GPT-6 Astra and DeepSeek-V4.1-Flash (DS-V4.1-Flash) with the same modeling tools, authoring resources, and resource limits as VibeArena, but receive direct tool-use prompts without the specialized construction pipeline or cross-world memory.
Unless otherwise specified, all agentic components in VibeArena use GPT-6 Astra with reasoning effort set to medium via the OpenAI API.
External baselines retain their published model configurations; controlled agent comparisons and ablations match tools and budgets, and ablations keep the backbone fixed.
SceneEval reports nine metrics for prompt consistency and spatial validity, while functional metrics on the Function-Room dataset track evolution.
FZC measures coverage of required functional zones, FOC coverage of functional-object slots, and FOP the fraction of generated objects that are valid and relevant under the prompt-specific annotation.
A separate interaction suite specifies opening, retrieval, and placement tasks before generation.
SceneEval-30 test scores are not used for experience updates or checkpoint selection.
The reference environment specifies Python 3.10, PyTorch 2.8, CUDA 12.6, Genesis 1.3.3, and Articraft.
The implementation stores run contracts with inputs, seeds, model settings, budgets, and snapshot identities, together with versioned programs, model-call reports, and execution traces.

\subsection{Baseline Result Sources and Evaluation Protocols}
\label{app:result_sources}

We report the baselines on SceneEval-30 using SceneCode's main-table protocol.
Following SceneSmith, our uncertainty terms are 95\% confidence-interval half-widths computed using the two-sided Student t critical value with one fewer degree of freedom than the scene count, multiplied by the sample standard deviation of scene-level scores and divided by the square root of the scene count (30 for SceneEval-30).
The intervals describe uncertainty in the mean across scenes, rather than variation across independent evolution runs.

\subsection{Object-Level Evaluation}
\label{app:object_evaluation}

\paragraph{Inputs and comparisons.}
Tab.~\ref{tab:asset_quality} compares the quality of objects constructed through code by scene generators from the same scene descriptions.
Each method derives object requirements within its own scene-generation process.
SceneCode retains its native modeling interface, and general-purpose agents receive the shared SDK and authoring resources.
Target object roles and attributes are defined from each scene description before viewing any generated output and are used only for evaluation.
The table reports the evolved VibeArena checkpoint.
Generator self-evolution is evaluated separately at scene level.
This comparison excludes object-prompted generators such as Articraft and methods that source objects from external 3D asset generators.

\paragraph{Scoring.}
We follow the GPTEval3D protocol and evaluate five criteria: text--asset alignment (Align.), 3D plausibility (Plaus.), texture--geometry coherency (T-G.), texture details (Text.), and geometry details (Geo.).
Target object roles are matched across methods before applying the standard GPTEval3D pairwise evaluation and Elo aggregation.
For each matched role, an independent visual evaluator compares assets from two methods using matched multiview RGB and surface-normal renders.
Pairwise preferences are aggregated into criterion-specific Elo ratings using the official GPTEval3D implementation \textit{compute\_glide\_elo}.
A controlled same-backend attribution is reported in Appendix~\ref{app:object_attribution}.

\subsection{Physical Stability Evaluation}
\label{app:physical_stability}

\paragraph{Published metrics.}
Stab. follows SAGE's Section 4.1.1: the percentage of objects whose translation is at most 0.2\,m and rotation is at most 8 degrees after 120 simulation steps.
The remaining columns follow SceneWeaver's Appendix B.6, Tab.~A5: the percentages of objects displaced by more than 0.1\,m and 0.01\,m after three seconds, and the mean displacement, reported in centimeters in Tab.~\ref{tab:interaction_worlds}.
Both source protocols use Isaac Sim; the metrics measure passive stability.

\paragraph{Comparison methods.}
Tab.~\ref{tab:interaction_worlds} compares SceneSmith, SAGE, SceneCode, and VibeArena.
We exclude Code as Room because its released pipeline does not provide the dynamics configuration required for this evaluation.
Scene-level stability comparisons use the shared conversion and evaluation settings below.

\paragraph{Shared evaluation conditions.}
All methods are evaluated on the same scene descriptions with identical simulator settings, gravity, time step, collision handling, and rules for fixed architectural or mounted elements.
Each measurement starts from the exported scene configuration without an evaluation-time settling or repair pass.
Stability is measured at step 120, while displacement statistics are measured at step 180.
Displacement is the Euclidean distance between initial and final positions; the mean is reported in centimeters.
All objects, including large falls, have equal weight.
Object identities, scales, and authored articulation are preserved during conversion.
Failed loads are excluded from the object-level stability denominator.

\subsection{Downstream Fixed-Controller Evaluation}
\label{app:downstream_policy}

\paragraph{Baseline scope.}
We evaluate generated worlds from SceneSmith, SAGE, SceneCode, and VibeArena under a common task protocol.

\paragraph{Shared protocol.}
Each method receives matched task descriptions and robot specifications for pick-and-place, opening and retrieval, and mobile manipulation.
For each task family and method, we evaluate 30 SceneEval requests with ten matched reset seeds per request, giving 300 trials.
The task planner, motion, gripper, and navigation primitives, simulator configuration, trial seeds, and goal predicates are fixed across methods.
For VibeArena, construction-time diagnosis uses Genesis; the Tab.~\ref{tab:policy} trials run in Isaac Gym.
Worlds and experience snapshots are frozen before these trials; evaluation failures do not trigger world repair or cross-world updates.
Success is determined from simulator-state goal predicates.
End-to-end task success uses all 300 requested trials as its denominator; a generation or loading failure contributes ten unsuccessful trials.
Initial and evolved VibeArena use paired requests and trial seeds.

\paragraph{Qualitative result.}
Fig.~\ref{fig:panda_cup_execution} visualizes one successful Panda cup manipulation result in a VibeArena-generated world. The 350-step Genesis execution is replayed in Blender for display and is separate from the Isaac Gym trials used to compute Tab.~\ref{tab:policy}.

\subsection{Self-Evolution Evaluation Protocol}
\label{app:evolution_protocol}

\paragraph{Inputs and checkpoints.}
The learning inputs comprise 85 additional single-room descriptions from the SceneSmith dataset, excluding the SceneEval-100 subset and multi-room prompts, and 50 descriptions from the Function-Room dataset.
We partition the 135 learning descriptions into eight sequential rounds and repeat the full process five times with different seeds.
The descriptions supply construction experience throughout each mixed-source run; Fig.~\ref{fig:evolution_quality} reports mean generation quality across the five runs on these learning sets rather than on a held-out subset.
The independent SceneEval-30 test set consists of the 30 SceneEval-100 descriptions used in prior comparisons; it does not contribute to construction knowledge, agent harness updates, or checkpoint selection.
For each run, the initial checkpoint precedes cross-world experience accumulation, and the evolved checkpoint is the final snapshot at round $R=8$.
Both checkpoints from each run are evaluated on the same SceneEval-30 descriptions with experience updates disabled during testing; the main-table VibeArena means aggregate the five runs.

\paragraph{Paired improvement analysis.}
\label{app:paired_improvement}
For each metric and evolution run $r$, we compute $d_r$ as the evolved-minus-initial difference between mean scores on the same 30 SceneEval descriptions.
Tab.~\ref{tab:paired_scene_improvement} reports the mean difference across the five independent runs and its 95\% Student-$t$ confidence interval; negative changes improve COL and OOB.

\begin{table}[t]
    \centering
    \caption{Paired SceneEval-30 changes in percentage points. Intervals use five evolution runs as statistical units; scene-level method intervals use descriptions.}
    \label{tab:paired_scene_improvement}
    \small
    \begin{tabular}{lrr}
        \toprule
        Metric & Mean change & 95\% CI \\
        \midrule
        CNT & $+3.4$ & $[+2.76,+4.04]$ \\
        ATR & $+3.8$ & $[+2.94,+4.66]$ \\
        OOR & $+5.4$ & $[+3.64,+7.16]$ \\
        OAR & $+4.4$ & $[+3.19,+5.61]$ \\
        SUP & $+4.2$ & $[+3.26,+5.14]$ \\
        ACC & $+2.2$ & $[+0.91,+3.49]$ \\
        NAV & $+0.4$ & $[+0.20,+0.60]$ \\
        COL & $-1.2$ & $[-1.70,-0.70]$ \\
        OOB & $-0.2$ & $[-0.40,0.00]$ \\
        \bottomrule
    \end{tabular}
\end{table}

\paragraph{Harness policy statistics.}
Tab.~\ref{tab:harness_statistics} organizes policy acceptance and use across the five evolution runs, together with outcomes by issue type.
Issue-type changes compare triggered cases with matched runs without that policy type and should not be summed across types.
Collision-check ordering increases cost in these runs despite passing the separate policy-acceptance gate.

\begin{table}[t]
    \centering
    \caption{Harness policy acceptance and use across five independent evolution runs. Issue-type changes are relative to matched runs without the corresponding policy type. Quality changes are in percentage points; token and time changes are relative percentages.}
    \label{tab:harness_statistics}
    \small
    \begin{tabular}{lr}
        \toprule
        Metric & Value \\
        \midrule
        Candidate policies evaluated & 30 \\
        Accepted policies & 12 \\
        Rejected policies & 18 \\
        Acceptance rate (accepted / evaluated) & 40\% (12/30) \\
        Policy invocations & 478 \\
        Trigger rate (triggered / eligible contexts) & 30\% (478/1600) \\
        Run coverage (world runs with policy use / total world runs) & 39\% (261/675) \\
        \bottomrule
    \end{tabular}
    \par\medskip
    \footnotesize
    \setlength{\tabcolsep}{4pt}
    \begin{tabular}{lrrrrrr}
        \toprule
        Issue type & Policies & Triggers & $\Delta$SR & $\Delta$COL & $\Delta$Tokens & $\Delta$Time \\
        \midrule
        Accessibility and clearance & 5 & 200 & +1.0 & $-0.2$ & $-3\%$ & $-5\%$ \\
        Collision-check ordering & 4 & 158 & +1.4 & $-0.4$ & $+2\%$ & $+4\%$ \\
        Failure diagnosis and repair routing & 3 & 120 & +1.8 & $-0.3$ & $-6\%$ & $-8\%$ \\
        \bottomrule
    \end{tabular}
\end{table}

\paragraph{Construction knowledge statistics.}
Tab.~\ref{tab:knowledge_statistics} summarizes construction knowledge and rule use across five evolution runs, each using the same 135 learning descriptions.
A determinate recommendation is counted as effective when the rule-guided construction or repair is followed by successful validation of the resulting world.

\begin{table}[t]
    \centering
    \caption{Construction knowledge and rule-use statistics across five evolution runs, each using 85 descriptions from the SceneSmith dataset and 50 from the Function-Room dataset. Percentages are rounded to whole numbers.}
    \label{tab:knowledge_statistics}
    \small
    \begin{tabular}{lr}
        \toprule
        Metric & Value \\
        \midrule
        Deduplicated conditional rules & 16 \\
        Validated construction templates & 12 \\
        Independent supporting instances per rule & 5 (most 4--7) \\
        Recorded exclusion conditions & 12 \\
        Rule--instance judgments & 675 \\
        Abstention rate & 20\% (135/675) \\
        Effective recommendations among determinate judgments & 76\% (410/540) \\
        \bottomrule
    \end{tabular}
\end{table}

\paragraph{Cost accounting.}
Tab.~\ref{tab:evolution} compares per-input generation cost for four scene-generation baselines and VibeArena at rounds $0$, $R/2$, and $R$, where $R$ is the total number of evolution rounds.
Each method is measured on the same requests within each input set; cost includes inspections, failed attempts, and revisions, averaged over all requests.
Checkpoint costs reflect joint changes in construction knowledge and harness policies on the same learning requests.
Tab.~\ref{tab:evolution_overhead} decomposes the overhead measured over 20 source scenes into three components: source-world construction; knowledge induction and its validation; and agent harness policy proposal and paired validation.

\begin{table}[!htbp]
    \centering
    \caption{VibeArena self-evolution cost for 20 source scenes. Tokens are in millions; time is in hours.}
    \label{tab:evolution_overhead}
    \footnotesize
    \setlength{\tabcolsep}{5pt}
    \begin{tabular}{lrr}
        \toprule
        Component & Tokens & Time \\
        \midrule
        Source worlds & 23.2 & 29.8 \\
        Knowledge updates & 3.4 & 5.6 \\
        Harness search & 10.4 & 14.9 \\
        \midrule
        Total & 37.0 & 50.3 \\
        Mean per source scene & 1.85 & 2.52 \\
        \bottomrule
    \end{tabular}
\end{table}
The mean cost is 1.85 million tokens and 2.52 hours per source scene.
Knowledge updates and harness search account for 0.69 million tokens and 1.03 hours of that per-scene cost.
Shared work is counted once, and failed candidates remain in the totals.
Elapsed time uses a fixed concurrency configuration.

\noindent\begin{minipage}{\linewidth}
    \centering
    \makeatletter\def\@captype{table}\makeatother
    \caption{Mean generation cost per learning description from the SceneSmith and Function-Room datasets across checkpoints. Tokens are in millions; time is in seconds.}
    \label{tab:evolution}
    \footnotesize
    \setlength{\tabcolsep}{0pt}
    \begin{tabular*}{\linewidth}{@{\extracolsep{\fill}}lrrrr@{}}
    \toprule
    & \multicolumn{2}{c}{SceneSmith dataset} & \multicolumn{2}{c}{Function-Room dataset} \\
    \cmidrule(lr){2-3}\cmidrule(l){4-5}
    Method & Tokens & Time (s) & Tokens & Time (s) \\
    \midrule
    SAGE & 1.85 & 8440 & 2.54 & 8160 \\
    SceneSmith & 0.32 & 8020 & 0.48 & 15300 \\
    SceneCode & 0.98 & 30969 & 0.89 & 22560 \\
    Code as Room & 0.89 & 1980 & 1.31 & 2330 \\
    \midrule
    \textbf{VibeArena (initial)} & \textbf{1.19} & \textbf{5611} & \textbf{1.13} & \textbf{5131} \\
    VibeArena (round 4) & 0.93 & 4840 & 0.92 & 4596 \\
    VibeArena (round 8) & 0.79 & 4160 & 0.82 & 4240 \\
    \bottomrule
    \end{tabular*}
\end{minipage}

\subsection{Ablation Protocols}
\label{app:ablation_protocol}

Tab.~\ref{tab:revision} contains four controlled comparisons: construction components, independently learned sources of self-evolution, experience representation, and experience consolidation.
The construction comparison uses the full initial pipeline as its reference; the evolution comparison uses the initial generator; the representation comparison uses no retrieved experience.
The scene columns are evaluated on the same 30 SceneEval descriptions, and SR is evaluated on the same diagnostic interaction suite across all 4 groups.

\paragraph{Data sources and shared controls.}
The SceneSmith and Function-Room datasets provide the learning descriptions used to collect accepted construction revisions for self-evolution.
SceneEval-30 is reserved for independent scene evaluation and does not contribute to experience collection or checkpoint selection.
The complete scene evaluation records CNT, ATR, OOR, OAR, SUP, ACC, NAV, COL, and OOB; Tab.~\ref{tab:revision} presents OOR, OAR, ACC, and COL alongside diagnostic interaction success (SR).
All variants retain the generation models, modeling SDK, output schema, and evaluation criteria.
Matched inputs and seeds support paired comparisons.
Resource limits are shared upper bounds rather than requirements to consume identical numbers of tokens.
Generation and scoring coverage are recorded alongside scene scores.

\paragraph{Interaction evaluation.}
The diagnostic suite contains 50 tasks with identical goals, initial conditions, controller, and simulation settings across variants.
For each task, each variant generates one world and evaluates it in five execution trials, resetting the world to its initial state before each trial.
The same trial seeds are used across variants.
Success is determined from simulator-state goal predicates.
Generation or loading failure contributes five unsuccessful trials; an execution failure contributes one unsuccessful trial.
SR measures task completion across the execution trials, including these failures.
Cross-world construction knowledge updates and agent harness updates are disabled throughout evaluation.
Tasks and repetitions sharing a generated world are grouped for uncertainty estimation.
The cross-generator evaluation in Section~\ref{sec:exp_policy} uses the same fixed-controller principle to compare the task usability of worlds from different methods.

\paragraph{Component isolation.}
Construction ablations use the initial harness without learned cross-world knowledge.
Without hierarchical IRs, the generator writes ArenaProgram directly.
Without scene context, generation and repair omit neighboring relations and access constraints.
Without realization maps, diagnosis and revision omit requirement-to-structure mappings.
Without execution revision, simulation observations do not guide construction edits.
All variants use the same final evaluation.

\paragraph{Independent learning paths.}
Knowledge-only evolution fixes the initial agent harness and updates construction knowledge; harness-only evolution disables learned knowledge retrieval and updates the agent harness.
Full evolution enables both mechanisms.
Each configuration starts from the same generator and follows the same learning descriptions from the SceneSmith and Function-Room datasets in the same order under matched resource caps.
All evaluation snapshots remain frozen throughout testing.

\paragraph{Experience representation.}
The representation comparison fixes the generator, initial harness, and archive of accepted source repairs; no experience omits the archive.
Repair examples and conditional rules derive from the same records and use identical retrieval, ranking, and context-token limits.
The plain-summary control uses the same selected repairs, describing the problem, accepted edit, and validation outcome in prose without explicit applicability predicates or numeric bounds.
All variants retain SDK documentation and modeling examples, and are tested on varied dimensions and neighboring layouts within supported mechanism families.

\paragraph{Cost accounting.}
For each learning-path variant, test-time tokens and elapsed time are averaged over attempted worlds, including failed generations and repairs.
Learning overhead includes source construction, rule induction and testing, and agent harness policy search where enabled.

\subsection{Controlled Object-Level Attribution}
\label{app:object_attribution}

\paragraph{Object-level attribution.}
To isolate VibeArena's contributions, we compare ObjectSpec-only, scene-context, and construction-knowledge conditions under the same Articraft SDK and compiler, object requirements, target scenes, authoring model, seeds, initial harness, and resource limits. Scene context adds neighboring relations and access clearances; knowledge adds validated templates and applicable conditional rules. We refit GPTEval3D Elo ratings over these three conditions and measure joint validity (successful compilation and required motion without joint-limit or self-collision violations) and target-operation success under the same controller. Generation failures count as functional failures.

\noindent\begin{minipage}{\linewidth}
    \centering
    \makeatletter\def\@captype{table}\makeatother
    \caption{Object-level attribution with a matched Articraft backend and ObjectSpec requirements. Visual columns are GPTEval3D Elo ratings refit within these three conditions; joint validity and operation success are percentages.}
    \label{tab:object_attribution}
    \footnotesize
    \setlength{\tabcolsep}{3pt}
    \begin{tabular*}{\linewidth}{@{\extracolsep{\fill}}lrrrrrrr@{}}
        \toprule
        Condition & Align. & Plaus. & T-G. & Text. & Geo. & Joint valid & Op. success \\
        \midrule
        ObjectSpec only & 947 & 983 & 981 & 997 & 992 & 71\% & 46\% \\
        + Scene context & 1008 & 999 & 1003 & 998 & 1002 & 79\% & 56\% \\
        + Construction knowledge & 1042 & 1021 & 1012 & 1008 & 1014 & 86\% & 66\% \\
        \bottomrule
    \end{tabular*}
\end{minipage}

\subsection{Experience Consolidation and Ablation}
\label{app:consolidation}

\paragraph{Scope.}
Consolidation manages conditional rules and scheduling policies accumulated during self-evolution.

\paragraph{Individual updates and cross-scene confirmation.}
Each update adds or revises one rule or policy while leaving the remaining active entries unchanged.
Before activation, new entries are evaluated on learning scenes distinct from their supporting traces.
Rules require validated support, while scheduling policies use the paired quality-and-cost criterion described in Appendix~\ref{app:harness}.
Confirmation and revalidation costs are included in the evolution budget.

\paragraph{Review, refinement, and retirement.}
Subsequent uses provide additional evidence about each active entry.
Repeated failures across applicable learning worlds trigger revalidation.
Confirmed regressions either refine an entry's applicability conditions or retire it from active use.

\paragraph{Controlled ablation.}
Tab.~\ref{tab:consolidation_ablation} compares full consolidation with variants that remove individual updates, cross-scene confirmation, or retirement.
All variants use matched eight-round evolution runs with the same learning order, random seeds, resource budgets, and frozen evaluation snapshots.
SceneEval-30 provides scene-level metrics, and the diagnostic interaction suite provides SR.

\clearpage
\subsection{\texorpdfstring{Additional Qualitative Results}{Additional Qualitative Results}}
\label{app:qualitative_views}

\begin{figure}[!htbp]
    \centering
    \includegraphics[width=.83\linewidth]{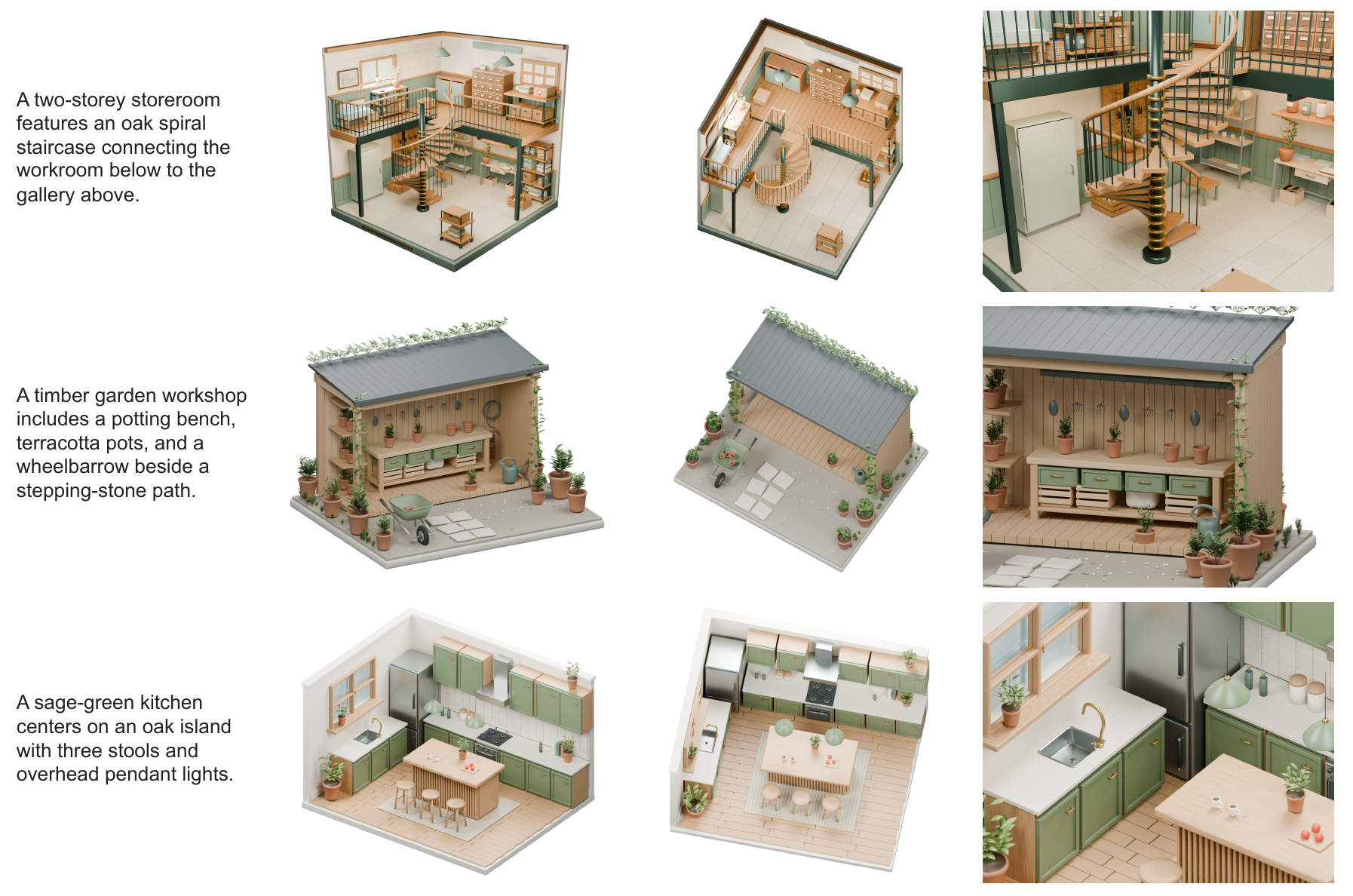}
    \caption{Additional views of the three VibeArena worlds in Fig.~\mbox{\ref{fig:pipeline}}. Each row shows two full-scene views and a close-up.}
    \label{fig:qualitative_views}
\end{figure}

Fig.~\mbox{\ref{fig:qualitative_views}} shows how objects and open space are arranged within each generated world.

\mbox{\textbf{Three new scene prompts.}} We use GPT to mimic the style of SceneEval prompts and randomly generate three room descriptions, then run VibeArena on all three. Fig.~\mbox{\ref{fig:scene_detail_views}} shows the resulting layouts and close-ups of the generated objects.

{\small
\mbox{\textbf{Listening room.}} A windowless listening room with teal acoustic panels, two burgundy chairs, a glass coffee table, and a turntable between two speakers.\par
\mbox{\textbf{Pastry studio.}} A pastry studio with arched windows, blue cabinets, a central baking island, a glass pastry display, and two dining chairs.\par
\mbox{\textbf{Hotel study.}} A study with a curtained picture window, walnut desk, filled bookcase, stone fireplace, and two leather armchairs around a coffee table.\par
}

\smallskip
\noindent\begin{minipage}{\linewidth}
{\centering
\setlength{\fboxsep}{1.5pt}%
\fcolorbox{black!18}{white}{%
    \includegraphics[width=\dimexpr.94\linewidth-2\fboxsep-2\fboxrule\relax]{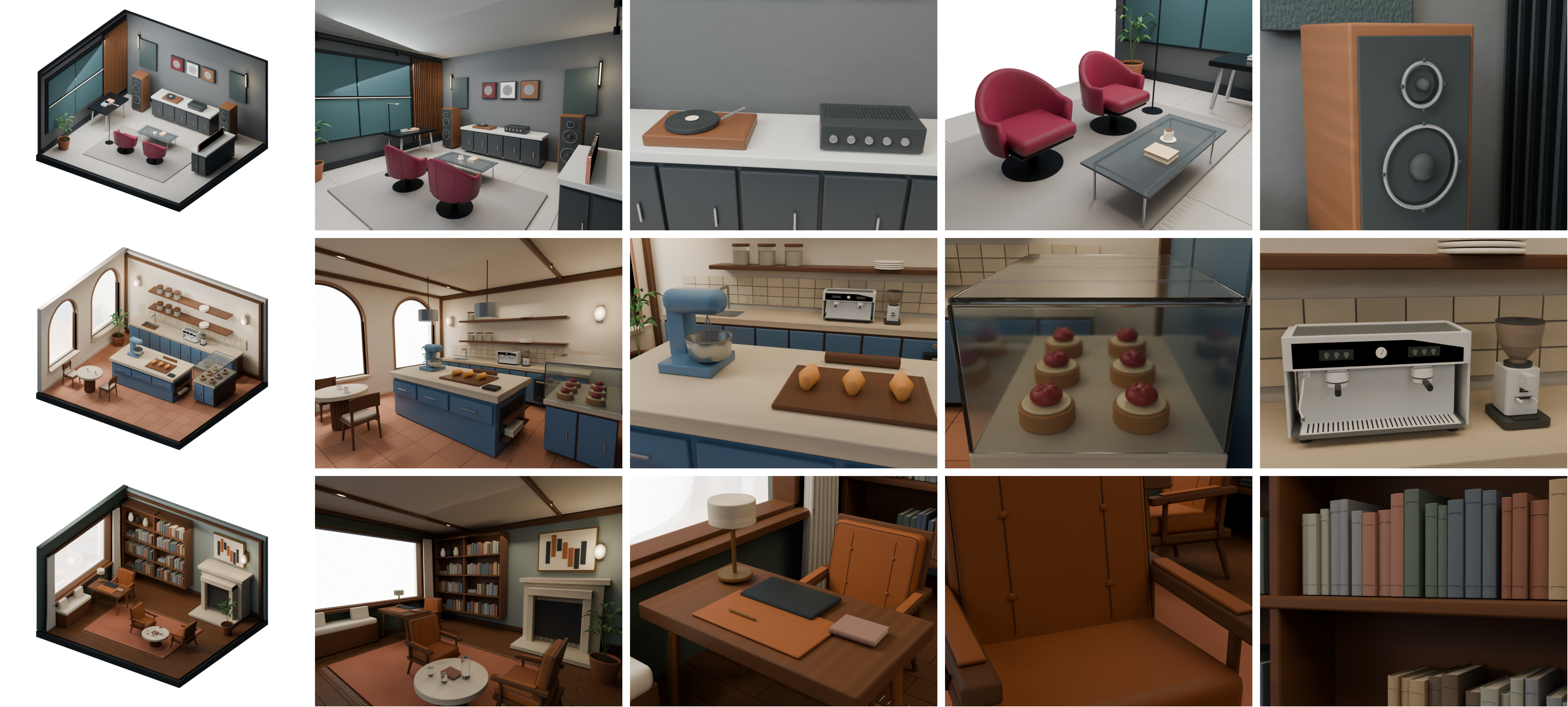}%
}\par
\makeatletter\def\@captype{figure}\makeatother
\caption{VibeArena outputs for three randomly generated prompts. From top to bottom, the rows show a listening room, a pastry studio, and a hotel study.}
\label{fig:scene_detail_views}
}
\end{minipage}\par\medskip

\begingroup
\section{\texorpdfstring{Retrieval, Robot Execution, and Evaluation Details}{Retrieval, Robot Execution, and Evaluation Details}}
\label{app:execution_details}

\subsection{\texorpdfstring{Retrieved Experience and the Prose Control}{Retrieved Experience and the Prose Control}}
\label{app:execution_details_retrieval}
We retrieve up to three records from the same archive of accepted repairs. The representation comparison holds the selected record IDs, ranking, and context budget fixed. A plain summary describes the failure, edit, and validation outcome. The information-matched prose control also retains the bounds, applicability conditions, and scope of the structured record.

\paragraph{\texorpdfstring{Illustrative inputs from an offline retrieval example.}{Illustrative inputs from an offline retrieval example.}}
The three versions below describe the same placement repair.

\begin{description}
  \item[Conditional record.] Mechanism is articulated storage with a revolute joint about its local \mbox{\(z\)}-axis. The neighbor is a support surface. The normalized distance is in \mbox{\([1.02,1.25]\)}, and the joint-local \mbox{\(x\)}-offset is in \mbox{\([-1.05,-0.77]\)}. Prefer the witnessed relative placement. The guidance covers tested instances. The verifier checks each new world independently.
  \item[Plain summary.] Revising the neighboring support surface's placement restored access to the articulated storage object.
  \item[Information-matched prose.] For an articulated storage mechanism with a revolute joint about its local \mbox{\(z\)}-axis, prefer the witnessed relative placement when the neighboring support surface is at a normalized distance of 1.02 to 1.25 and has a joint-local \mbox{\(x\)}-offset of \mbox{\(-1.05\)} to \mbox{\(-0.77\)}. The guidance covers tested instances. The verifier checks each new world independently.
\end{description}

\noindent With retrieval and validation held fixed, structured rules reached 71.6\% diagnostic success and matched prose reached 70.8\%. Tab.~\mbox{\ref{tab:execution_diagnostic_intervals}} reports the paired difference.

\subsection{\texorpdfstring{How the Robot Executes a Task in Genesis}{How the Robot Executes a Task in Genesis}}
\label{app:execution_details_genesis}
Genesis loads the generated world and robot, binds the joints and physical properties, and resets the scene to the task's initial state. A language-model planner orders available \mbox{\texttt{OperationSpec}} programs. The fixed executor runs each program's primitives. Each step has its own attempt limit and simulation-step budget.

\paragraph{\texorpdfstring{Motion and state.}{Motion and state.}}
The arm primitive samples a straight Cartesian path to a target position and solves inverse kinematics at each waypoint. The controller sends joint-position commands and advances the simulation. It rolls back a failed move when IK or joint tracking fails or the move introduces a collision pair. The gripper command specifies opening width, force limit, and execution steps. The held-object check uses contact on both fingers, a stable relative position, and absence of the external support contacts checked by the executor.

\noindent The executor reads privileged simulator state, including object and link poses, joint and gripper state, end-effector pose, contacts, and collisions. The formal arm primitive takes a position target. The current Genesis \mbox{\texttt{move\_embodiment}} primitive sets the base pose directly. The low-level skills stay fixed during evolution. The evolving harness controls when to inspect, validate, and repair the world.

\paragraph{\texorpdfstring{Example from a recorded cup lift.}{Example from a recorded cup lift.}}
A separate Genesis trajectory from office-117 shows a fixed-base Panda approaching, grasping, and lifting a cup through physical contact. The run lasted 765 steps (7.65 s). The cup center rose from 0.8864 m to 1.0553 m, a lift of 16.89 cm that exceeded the 6 cm threshold. The cup used a cylindrical collision proxy. Fig.~\mbox{\ref{fig:panda_cup_execution}} shows another trajectory.

\subsection{\texorpdfstring{Downstream Task Specifications}{Downstream Task Specifications}}
\label{app:execution_details_tasks}
The Isaac Gym evaluation uses three task families. The first two use a fixed-base Panda and parallel gripper. The mobile family mounts the Panda on a planar base. Table~\mbox{\ref{tab:execution_tasks}} lists their initial states, reset ranges, skill sequences, and completion criteria.

\noindent\begin{minipage}{\linewidth}
\begin{center}
\refstepcounter{table}\label{tab:execution_tasks}
\small\mbox{\textbf{Table \thetable.}} Task specifications for the three downstream evaluation families. TCP denotes the tool center point.\par\smallskip
\end{center}
{\small
\setlength{\tabcolsep}{4pt}
\renewcommand{\arraystretch}{1.20}
\newcommand{\taskcell}[1]{\raggedright #1}
\noindent\colorbox{white}{%
\begin{tabular}{@{}p{.15\linewidth}p{.25\linewidth}p{.27\linewidth}p{.25\linewidth}@{}}
\toprule
 & \textbf{Pick-and-place} & \textbf{Opening and retrieval} & \textbf{Mobile manipulation}\\
\midrule
\taskcell{Initial state} & \taskcell{Object supported at the source, gripper open} & \taskcell{Storage closed, target inside, gripper open} & \taskcell{Base in the start region, arm at home, target supported}\tabularnewline
\taskcell{Reset variation} & \taskcell{Object \(xy\) within \(\pm2\) cm and yaw within \(\pm5^\circ\)} & \taskcell{Same object variation. Joint within the first 2\% of its closed range} & \taskcell{Base \(xy\) within \(\pm5\) cm and yaw within \(\pm5^\circ\). Same object variation}\tabularnewline
\taskcell{Skill sequence} & \taskcell{Approach, grasp, lift, transport, release} & \taskcell{Approach handle, grasp, open, retrieve, place} & \taskcell{Move to approach region, stop, grasp, transport, place}\tabularnewline
\taskcell{Success} & \taskcell{Lift at least 6 cm. Release into the target region and achieve stable support} & \taskcell{Reach at least 70\% of the required opening range. Retrieve and place the target} & \taskcell{Reach the approach region and complete pick-and-place}\tabularnewline
\taskcell{Tolerances} & \taskcell{TCP within 2 cm. Final object position within 5 cm} & \taskcell{Joint error at most 0.05 rad for revolute joints or 1 cm for prismatic joints. Same placement criteria} & \taskcell{Base within 10 cm and \(5^\circ\). Same manipulation criteria}\tabularnewline
\taskcell{Trial horizon} & \taskcell{20 s} & \taskcell{30 s} & \taskcell{60 s}\tabularnewline
\bottomrule
\end{tabular}}
}
\end{minipage}\par

\paragraph{\texorpdfstring{Control, retries, and safety.}{Control, retries, and safety.}}
The controller updates joint positions every 0.01 s. Each skill has up to three attempts within the same trial horizon, with no trial restart. After release, the object must remain supported and move at less than 2 cm/s for 0.5 s. The safety check permits intended gripper and support contacts. It flags self-collision, unintended contact between the robot and the environment, and penetration above 5 mm. This check includes the mobile base. Generation and loading failures count as unsuccessful trials.

\subsection{\texorpdfstring{Diagnosing and Revalidating a Repair}{Diagnosing and Revalidating a Repair}}
\label{app:execution_details_trace}
\paragraph{\texorpdfstring{Recorded Genesis execution.}{Recorded Genesis execution.}}
In a controlled kitchen test, the task was to open a cabinet, reveal a cup, reach it, pick it up, and place it on a table. Opening and revealing passed. Reach failed at the cup's target position \mbox{\([2.8,-0.15,0.65]\)} m with a reported IK residual of 2.00597. Pick and place then failed their preconditions.

\noindent Four candidate edits targeted cup placement, cabinet joint settings, the cabinet implementation, or cup scale. All four retained three counterexamples. A predefined control edit moved only the cup to \mbox{\([0.45,-0.15,0.65]\)} m. On rerun, the reach residual fell to about \mbox{\(6.46\times10^{-5}\)} and all five transitions passed. Both previously passing transitions remained valid and the task objective was unchanged. Acceptance used the historical contract. The trace shows how a controlled placement intervention restored reachability under that contract.

\paragraph{\texorpdfstring{Scope checks in the current protocol.}{Scope checks in the current protocol.}}
An offline test of Appendix~\mbox{\ref{app:revision}} starts with a bounding-box overlap. The test considers the implementation, object, scene, and physics layers. Two matched probe pairs use simulated outcomes to support a placement change. The scope check permits only the declared placement field. The test then exercises recompilation, validation of the protected task and safety conditions, and commitment of the accepted version.

\subsection{\texorpdfstring{Paired Results and Trial Accounting}{Paired Results and Trial Accounting}}
\label{app:execution_details_statistics}
Full self-evolution increased diagnostic success from 67.2\% to 73.2\%, a gain of 6.0 percentage points.

\noindent\begin{minipage}{\linewidth}
\begin{center}
\refstepcounter{table}\label{tab:execution_diagnostic_intervals}
\small\mbox{\textbf{Table \thetable.}} Diagnostic success rates and paired differences. Differences and intervals are in percentage points.\par\smallskip
\small
\setlength{\tabcolsep}{4pt}
\colorbox{white}{%
\begin{tabular}{@{}lrrrr@{}}
\toprule
\textbf{Comparison (A vs.\ B)} & \textbf{A (\%)} & \textbf{B (\%)} & \textbf{A--B} & \textbf{95\% CI}\\
\midrule
Conditional rules vs.\ plain summaries & 71.6 & 69.6 & \(+2.0\) & \([+1.21,+2.79]\)\\
Structured rules vs.\ matched prose & 71.6 & 70.8 & \(+0.8\) & \([+0.45,+1.15]\)\\
Full vs.\ without individual updates & 73.2 & 72.1 & \(+1.1\) & \([-0.78,+3.02]\)\\
Full vs.\ without cross-scene confirmation & 73.2 & 71.5 & \(+1.7\) & \([-0.38,+3.74]\)\\
Full vs.\ without retirement & 73.2 & 72.6 & \(+0.6\) & \([-1.21,+2.49]\)\\
\bottomrule
\end{tabular}}
\end{center}
\end{minipage}\par

\noindent The diagnostic suite uses 50 tasks with five resets each, for 250 trials per variant. Resets that share a generated world are grouped for uncertainty estimation (Appendix~\mbox{\ref{app:ablation_protocol}}). The downstream evaluation uses 30 requests with ten matched resets each, for 300 trials per family and condition. Initial and evolved conditions use the same requests and reset seeds (Appendix~\mbox{\ref{app:downstream_policy}}).

\noindent The evolved system gained \mbox{\(+10.4\)}, \mbox{\(+13.0\)}, and \mbox{\(+8.0\)} percentage points on pick-and-place, opening and retrieval, and mobile manipulation, respectively (Tab.~\mbox{\ref{tab:policy}}).

\endgroup


\begin{thebibliography}{54}
\providecommand{\natexlab}[1]{#1}
\providecommand{\url}[1]{\texttt{#1}}
\expandafter\ifx\csname urlstyle\endcsname\relax
  \providecommand{\doi}[1]{doi: #1}\else
  \providecommand{\doi}{doi: \begingroup \urlstyle{rm}\Url}\fi

\bibitem[Cao et~al.(2026{\natexlab{a}})Cao, Chen, Pan, and Liu]{cao2026physx}
Ziang Cao, Zhaoxi Chen, Liang Pan, and Ziwei Liu.
\newblock Physx-3d: Physical-grounded 3d asset generation.
\newblock \emph{Advances in Neural Information Processing Systems},
  38:\penalty0 93771--93784, 2026{\natexlab{a}}.

\bibitem[Cao et~al.(2026{\natexlab{b}})Cao, Hong, Chen, Pan, and
  Liu]{cao2026physx1}
Ziang Cao, Fangzhou Hong, Zhaoxi Chen, Liang Pan, and Ziwei Liu.
\newblock Physx-anything: Simulation-ready physical 3d assets from single
  image.
\newblock In \emph{Proceedings of the IEEE/CVF Conference on Computer Vision
  and Pattern Recognition}, pp.\  5839--5848, 2026{\natexlab{b}}.

\bibitem[Chen et~al.(2026)Chen, Xia, Peng, Zhang, Ma, Qian, Jiao, Zhou, Ye,
  Zhang, et~al.]{chen2026agentic}
Guanxiong Chen, Qianjun Xia, Jiawei Peng, Heng Zhang, Bole Ma, Justin Qian,
  Ziyi Jiao, Bingyang Zhou, Luoxin Ye, Kaifeng Zhang, et~al.
\newblock Agentic real2sim: Physics-based world modeling with vision-language
  agents.
\newblock \emph{arXiv preprint arXiv:2607.19190}, 2026.

\bibitem[Chen et~al.(2025)Chen, Shapovalov, Laina, Monnier, Wang, Novotny, and
  Vedaldi]{chen2025partgen}
Minghao Chen, Roman Shapovalov, Iro Laina, Tom Monnier, Jianyuan Wang, David
  Novotny, and Andrea Vedaldi.
\newblock Partgen: Part-level 3d generation and reconstruction with multi-view
  diffusion models.
\newblock In \emph{2025 IEEE/CVF Conference on Computer Vision and Pattern
  Recognition (CVPR)}, pp.\  5881--5892. IEEE, 2025.

\bibitem[Cheng et~al.(2026)Cheng, Gong, Sun, Yao, Yang, and
  Li]{cheng2026ego2world}
Qinchuan Cheng, Zhantao Gong, Pengzhan Sun, Angela Yao, Xulei Yang, and Shijie
  Li.
\newblock Ego2world: Compiling egocentric cooking videos into executable worlds
  for belief-state planning.
\newblock \emph{arXiv preprint arXiv:2605.13335}, 2026.

\bibitem[Dai et~al.(2026)Dai, Li, Tang, Wang, Lian, Xu, Qin, Xu, Dai, Wang,
  et~al.]{dai2026meshcoder}
Bingquan Dai, Luo Li, Qihong Tang, Jie Wang, Xinyu Lian, Hao Xu, Minghan Qin,
  Xudong Xu, Bo~Dai, Haoqian Wang, et~al.
\newblock Meshcoder: Llm-powered structured mesh code generation from point
  clouds.
\newblock \emph{Advances in Neural Information Processing Systems},
  38:\penalty0 8917--8954, 2026.

\bibitem[Dennis et~al.(2020)Dennis, Jaques, Vinitsky, Bayen, Russell, Critch,
  and Levine]{dennis2020emergent}
Michael Dennis, Natasha Jaques, Eugene Vinitsky, Alexandre Bayen, Stuart
  Russell, Andrew Critch, and Sergey Levine.
\newblock Emergent complexity and zero-shot transfer via unsupervised
  environment design.
\newblock \emph{Advances in neural information processing systems},
  33:\penalty0 13049--13061, 2020.

\bibitem[Faldor et~al.(2025)Faldor, Zhang, Cully, and Clune]{faldor2025omni}
Maxence Faldor, Jenny Zhang, Antoine Cully, and Jeff Clune.
\newblock Omni-epic: Open-endedness via models of human notions of
  interestingness with environments programmed in code.
\newblock In \emph{International Conference on Learning Representations},
  volume 2025, pp.\  85260--85385, 2025.

\bibitem[Feng et~al.(2026)Feng, Zuo, Liang, Hu, Hu, Wu, Zhang, Fang, and
  Liu]{feng2026funcroom}
Hao Feng, Zhi Zuo, MingJian Liang, Jingyu Hu, Xiaowei Hu, Liupengfei Wu, Dian
  Zhang, Guoxin Fang, and Zhengzhe Liu.
\newblock Funcroom-agent: Sequential feed-forward 3d functional indoor scene
  generation.
\newblock \emph{arXiv preprint arXiv:2608.29519}, 2026.

\bibitem[{Genesis AI Team}(2026)]{genesis2026genesisworld}
{Genesis AI Team}.
\newblock The role of simulation in scalable robotics, {Genesis World 1.0}, and
  the path forward.
\newblock \emph{Genesis AI Blog}, May 2026.

\bibitem[Jones et~al.(2020)Jones, Barton, Xu, Wang, Jiang, Guerrero, Mitra, and
  Ritchie]{jones2020shapeassembly}
R~Kenny Jones, Theresa Barton, Xianghao Xu, Kai Wang, Ellen Jiang, Paul
  Guerrero, Niloy~J Mitra, and Daniel Ritchie.
\newblock Shapeassembly: Learning to generate programs for 3d shape structure
  synthesis.
\newblock \emph{ACM Transactions on Graphics (TOG)}, 39\penalty0 (6):\penalty0
  1--20, 2020.

\bibitem[Kang et~al.(2026)Kang, Ye, Liu, Mantri, Mao, Fleming, Regmi, and
  Qin]{kang2026simworld}
Haoqiang Kang, Xiaokang Ye, Yuhan Liu, Siddhant~Hitesh Mantri, Lingjun Mao,
  James Fleming, Drishti Regmi, and Lianhui Qin.
\newblock Simworld studio: Automatic environment generation with evolving
  coding agent for embodied agent learning.
\newblock \emph{arXiv preprint arXiv:2605.09423}, 2026.

\bibitem[Le et~al.(2025)Le, Xie, Liang, Wang, Yang, Ma, Vedder, Krishna,
  Jayaraman, and Eaton]{le2025articulate}
Long Le, Jason Xie, William Liang, Hung-Ju Wang, Yue Yang, Yecheng~Jason Ma,
  Kyle Vedder, Arjun Krishna, Dinesh Jayaraman, and Eric Eaton.
\newblock Articulate-anything: Automatic modeling of articulated objects via a
  vision-language foundation model.
\newblock In \emph{International Conference on Learning Representations},
  volume 2025, pp.\  17578--17602, 2025.

\bibitem[Lehrach et~al.(2026)Lehrach, Hennes, Lazaro-Gredilla, Lou, Wendelken,
  Li, Dedieu, Lanctot, Iscen, Schultz, et~al.]{lehrach2026code}
Wolfgang Lehrach, Daniel Hennes, Miguel Lazaro-Gredilla, Xinghua Lou, Carter
  Wendelken, Zun Li, Antoine Dedieu, Marc Lanctot, Atil Iscen, John Schultz,
  et~al.
\newblock Code world models for general game playing.
\newblock In \emph{International Conference on Learning Representations},
  volume 2026, pp.\  133870--133927, 2026.

\bibitem[Li et~al.(2023)Li, Zhang, Wong, Gokmen, Srivastava,
  Mart{\'\i}n-Mart{\'\i}n, Wang, Levine, Lingelbach, Sun,
  et~al.]{li2023behavior}
Chengshu Li, Ruohan Zhang, Josiah Wong, Cem Gokmen, Sanjana Srivastava, Roberto
  Mart{\'\i}n-Mart{\'\i}n, Chen Wang, Gabrael Levine, Michael Lingelbach,
  Jiankai Sun, et~al.
\newblock Behavior-1k: A benchmark for embodied ai with 1,000 everyday
  activities and realistic simulation.
\newblock In \emph{Conference on Robot Learning}, pp.\  80--93. PMLR, 2023.

\bibitem[Li et~al.(2026)Li, Liao, and Zhu]{li2026recursive}
Zhiqi Li, Yuxuan Liao, and Bo~Zhu.
\newblock Recursive code world models: Building complex worlds through
  recursive scene programs.
\newblock \emph{arXiv preprint arXiv:2609.11499}, 2026.

\bibitem[Liang et~al.(2024)Liang, Wang, Wang, Bastani, Jayaraman, and
  Ma]{liang2024eurekaverse}
William Liang, Sam Wang, Hung-Ju Wang, Osbert Bastani, Dinesh Jayaraman, and
  Yecheng~Jason Ma.
\newblock Eurekaverse: Environment curriculum generation via large language
  models.
\newblock \emph{arXiv preprint arXiv:2411.01775}, 2024.

\bibitem[Lin et~al.(2026)Lin, Lin, Pan, Yan, Yiqiang, Mu, and
  Fragkiadaki]{lin2026partcrafter}
Yuchen Lin, Chenguo Lin, Panwang Pan, Honglei Yan, Feng Yiqiang, Yadong Mu, and
  Katerina Fragkiadaki.
\newblock Partcrafter: Structured 3d mesh generation via compositional latent
  diffusion transformers.
\newblock \emph{Advances in Neural Information Processing Systems},
  38:\penalty0 35387--35415, 2026.

\bibitem[Liu et~al.(2026)Liu, Yu, Jiang, Qu, Zhao, Liu, Kim, Zhou, Kim, Ren,
  et~al.]{liu2026spade}
Bo~Liu, Simon Yu, Yiding Jiang, Ao~Qu, Andrew Zhao, Zichen Liu, Junsu Kim,
  Zijian Zhou, Seungone Kim, Tongzheng Ren, et~al.
\newblock Spade: Self-play in adaptive synthetic executable environments.
\newblock \emph{arXiv preprint arXiv:2608.19197}, 2026.

\bibitem[Nasiriany et~al.(2026)Nasiriany, Nasiriany, Maddukuri, and
  Zhu]{nasiriany2026robocasa365}
Soroush Nasiriany, Sep Nasiriany, Abhiram Maddukuri, and Yuke Zhu.
\newblock Robocasa365: A large-scale simulation framework for training and
  benchmarking generalist robots.
\newblock In \emph{International Conference on Learning Representations},
  volume 2026, pp.\  98643--98667, 2026.

\bibitem[Ning et~al.(2026)Ning, Ye, Wu, Sun, Zhu, Li, Zhang, and
  Liu]{ning2026vibeworlding}
Yansong Ning, Jingwen Ye, Zhongkai Wu, Yang Sun, Yiqin Zhu, Xingyi Li, Weidong
  Zhang, and Hao Liu.
\newblock Vibeworlding: Can multimodal agents construct 3d open worlds
  end-to-end?
\newblock \emph{arXiv preprint arXiv:2608.15265}, 2026.

\bibitem[Parker-Holder et~al.(2022)Parker-Holder, Jiang, Dennis, Samvelyan,
  Foerster, Grefenstette, and Rockt{\"a}schel]{parker2022evolving}
Jack Parker-Holder, Minqi Jiang, Michael Dennis, Mikayel Samvelyan, Jakob
  Foerster, Edward Grefenstette, and Tim Rockt{\"a}schel.
\newblock Evolving curricula with regret-based environment design.
\newblock In \emph{International Conference on Machine Learning}, pp.\
  17473--17498. PMLR, 2022.

\bibitem[Pfaff et~al.(2026)Pfaff, Cohn, Zakharov, Cory, and
  Tedrake]{pfaff2026scenesmith}
Nicholas Pfaff, Thomas Cohn, Sergey Zakharov, Rick Cory, and Russ Tedrake.
\newblock Scenesmith: Agentic generation of simulation-ready indoor scenes.
\newblock In \emph{Forty-third International Conference on Machine Learning},
  2026.

\bibitem[Pun et~al.(2026)Pun, Tam, Wang, Huo, Chang, and Savva]{pun2026hsm}
Hou In~Derek Pun, Hou In~Ivan Tam, Austin~T Wang, Xiaoliang Huo, Angel~X Chang,
  and Manolis Savva.
\newblock {HSM}: Hierarchical scene motifs for multi-scale indoor scene
  generation.
\newblock In \emph{2026 International Conference on 3D Vision (3DV)}, pp.\
  1356--1367. IEEE, 2026.

\bibitem[Raistrick et~al.(2024)Raistrick, Mei, Kayan, Yan, Zuo, Han, Wen,
  Parakh, Alexandropoulos, Lipson, et~al.]{raistrick2024infinigen}
Alexander Raistrick, Lingjie Mei, Karhan Kayan, David Yan, Yiming Zuo, Beining
  Han, Hongyu Wen, Meenal Parakh, Stamatis Alexandropoulos, Lahav Lipson,
  et~al.
\newblock Infinigen indoors: Photorealistic indoor scenes using procedural
  generation.
\newblock In \emph{2024 IEEE/CVF Conference on Computer Vision and Pattern
  Recognition (CVPR)}, pp.\  21783--21794. IEEE, 2024.

\bibitem[Ran et~al.(2026)Ran, Zhang, Zhong, Luo, and Dai]{ran2026pair2scene}
Xingjian Ran, Shujie Zhang, Weipeng Zhong, Li~Luo, and Bo~Dai.
\newblock Pair2scene: Learning local object relations for procedural scene
  generation.
\newblock \emph{arXiv preprint arXiv:2604.11808}, 2026.

\bibitem[Shinn et~al.(2023)Shinn, Cassano, Gopinath, Narasimhan, and
  Yao]{shinn2023reflexion}
Noah Shinn, Federico Cassano, Ashwin Gopinath, Karthik Narasimhan, and Shunyu
  Yao.
\newblock Reflexion: Language agents with verbal reinforcement learning.
\newblock \emph{Advances in neural information processing systems},
  36:\penalty0 8634--8652, 2023.

\bibitem[Sun et~al.(2025)Sun, Liu, Gu, Lim, Bhat, Tombari, Li, Haber, and
  Wu]{sun2025layoutvlm}
Fan-Yun Sun, Weiyu Liu, Siyi Gu, Dylan Lim, Goutam Bhat, Federico Tombari,
  Manling Li, Nick Haber, and Jiajun Wu.
\newblock {LayoutVLM}: Differentiable optimization of {3D} layout via
  vision-language models.
\newblock In \emph{2025 IEEE/CVF Conference on Computer Vision and Pattern
  Recognition (CVPR)}, pp.\  29469--29478. IEEE, 2025.

\bibitem[Tam et~al.(2026)Tam, Pun, Wang, Chang, and Savva]{tam2026sceneeval}
Hou In~Ivan Tam, Hou In~Derek Pun, Austin~T Wang, Angel~X Chang, and Manolis
  Savva.
\newblock {SceneEval}: Evaluating semantic coherence in text-conditioned {3D}
  indoor scene synthesis.
\newblock In \emph{2026 IEEE/CVF Winter Conference on Applications of Computer
  Vision (WACV)}, pp.\  7355--7365. IEEE, 2026.

\bibitem[Tang et~al.(2026)Tang, Shimada, Meng, Bi, Liu, Wang, Xiao, Tan, Zhang,
  Huang, et~al.]{tang2026bvb}
Yolo~Y Tang, Daiki Shimada, Jiayue Meng, Jing Bi, Pinxin Liu, Yicheng Wang,
  Yunzhong Xiao, Zhangyun Tan, Zeliang Zhang, Chao Huang, et~al.
\newblock Bvb: Benchmarking agentic video understanding via programmatic
  reconstruction in blender.
\newblock \emph{arXiv preprint arXiv:2609.15478}, 2026.

\bibitem[Wang et~al.(2023{\natexlab{a}})Wang, Xie, Jiang, Mandlekar, Xiao, Zhu,
  Fan, and Anandkumar]{wang2023voyager}
Guanzhi Wang, Yuqi Xie, Yunfan Jiang, Ajay Mandlekar, Chaowei Xiao, Yuke Zhu,
  Linxi Fan, and Anima Anandkumar.
\newblock Voyager: An open-ended embodied agent with large language models.
\newblock \emph{arXiv preprint arXiv:2305.16291}, 2023{\natexlab{a}}.

\bibitem[Wang et~al.(2026{\natexlab{a}})Wang, Cai, Chen, Chi, Sun, Dai, Hung,
  Guo, Ren, Yao, et~al.]{wang2026code}
Hanyang Wang, Yimo Cai, Weiliang Chen, Jiawei Chi, Haowen Sun, Qiyu Dai,
  Yi-Hsin Hung, Xingzhuo Guo, Jinshan Ren, Runmao Yao, et~al.
\newblock Code as worlds: Agentic discovery of executable world representations
  for physical reasoning.
\newblock \emph{arXiv preprint arXiv:2608.27549}, 2026{\natexlab{a}}.

\bibitem[Wang et~al.(2024)Wang, Ling, Yuan, Shridhar, Bao, Qin, Wang, Xu, and
  Wang]{wang2024gensim}
Lirui Wang, Yiyang Ling, Zhecheng Yuan, Mohit Shridhar, Chen Bao, Yuzhe Qin,
  Bailin Wang, Huazhe Xu, and Xiaolong Wang.
\newblock Gensim: Generating robotic simulation tasks via large language
  models.
\newblock In \emph{International Conference on Learning Representations},
  volume 2024, pp.\  4890--4924, 2024.

\bibitem[Wang et~al.(2026{\natexlab{b}})Wang, Wang, Li, Yang, Lin, Li, and
  Cheng]{wang2026scenecode}
Puyi Wang, Yuhao Wang, Linjie Li, Zhengyuan Yang, Kevin~Qinghong Lin, Yangguang
  Li, and Yu~Cheng.
\newblock Scenecode: Executable world programs for editable indoor scenes with
  articulated objects.
\newblock \emph{arXiv preprint arXiv:2605.19587}, 2026{\natexlab{b}}.

\bibitem[Wang et~al.(2019)Wang, Lehman, Clune, and Stanley]{wang2019paired}
Rui Wang, Joel Lehman, Jeff Clune, and Kenneth~O Stanley.
\newblock Paired open-ended trailblazer (poet): Endlessly generating
  increasingly complex and diverse learning environments and their solutions.
\newblock \emph{arXiv preprint arXiv:1901.01753}, 2019.

\bibitem[Wang et~al.(2026{\natexlab{c}})Wang, Liu, Ding, Choi, Huang, Zhao, Li,
  Jiang, Yu, Liu, et~al.]{wang2026embodiedgen}
Xinjie Wang, Liu Liu, Taojun Ding, Andrew Choi, Chaodong Huang, Mengao Zhao,
  Ziang Li, Jackson Jiang, Chunlei Yu, Shengxiang Liu, et~al.
\newblock Embodiedgen v2: An agentic, simulation-ready 3d world engine for
  embodied ai.
\newblock \emph{arXiv preprint arXiv:2607.07459}, 2026{\natexlab{c}}.

\bibitem[Wang et~al.(2023{\natexlab{b}})Wang, Xian, Chen, Wang, Wang,
  Fragkiadaki, Erickson, Held, and Gan]{wang2023robogen}
Yufei Wang, Zhou Xian, Feng Chen, Tsun-Hsuan Wang, Yian Wang, Katerina
  Fragkiadaki, Zackory Erickson, David Held, and Chuang Gan.
\newblock Robogen: Towards unleashing infinite data for automated robot
  learning via generative simulation.
\newblock \emph{arXiv preprint arXiv:2311.01455}, 2023{\natexlab{b}}.

\bibitem[Wang et~al.(2026{\natexlab{d}})Wang, Yan, Bi, Yan, Tresp, and
  Ma]{wang2026metaskill}
Zefeng Wang, Minxi Yan, Jinhe Bi, Sikuan Yan, Volker Tresp, and Yunpu Ma.
\newblock Metaskill-evolve: Recursive self-improvement of llm agents via
  two-timescale meta-skill evolution.
\newblock \emph{arXiv preprint arXiv:2607.05297}, 2026{\natexlab{d}}.

\bibitem[Wei et~al.(2026)Wei, Shi, Lin, He, Liu, Sang, Bei, Ning, Zou, Li,
  et~al.]{wei2026evo}
Tianxin Wei, Zhan Shi, Minhua Lin, Bing He, Zewen Liu, Yisi Sang, Yuanchen Bei,
  Xuying Ning, Jiaru Zou, Ting-Wei Li, et~al.
\newblock Evo-harness: Context-to-harness skill compilation for self-evolving
  agents.
\newblock \emph{arXiv preprint arXiv:2608.15071}, 2026.

\bibitem[Wu et~al.(2024)Wu, Yang, Li, Zhang, Liu, Guibas, Lin, and
  Wetzstein]{wu2024gpt}
Tong Wu, Guandao Yang, Zhibing Li, Kai Zhang, Ziwei Liu, Leonidas Guibas, Dahua
  Lin, and Gordon Wetzstein.
\newblock {GPT-4V(ision)} is a human-aligned evaluator for text-to-{3D}
  generation.
\newblock In \emph{2024 IEEE/CVF Conference on Computer Vision and Pattern
  Recognition (CVPR)}, pp.\  22227--22238. IEEE, 2024.

\bibitem[Wu et~al.(2026)Wu, Xin, Hou, Chen, Lyu, Zhang, and Zhang]{wu2026urdf}
Zhuangzhe Wu, Yue Xin, Chengkai Hou, Minghao Chen, Yaoxu Lyu, Jieyu Zhang, and
  Shanghang Zhang.
\newblock Urdf-anything+: End-to-end generation for simulation-ready
  articulated assets.
\newblock \emph{arXiv preprint arXiv:2603.14010}, 2026.

\bibitem[Xia et~al.(2026{\natexlab{a}})Xia, Li, Li, Ma, Xu, Liu, Cui, Lin, Ma,
  Wang, et~al.]{xia2026sage}
Hongchi Xia, Xuan Li, Zhaoshuo Li, Qianli Ma, Jiashu Xu, Ming-Yu Liu, Yin Cui,
  Tsung-Yi Lin, Wei-Chiu Ma, Shenlong Wang, et~al.
\newblock Sage: Scalable agentic 3d scene generation for embodied ai.
\newblock \emph{arXiv preprint arXiv:2602.10116}, 2026{\natexlab{a}}.

\bibitem[Xia et~al.(2026{\natexlab{b}})Xia, Han, Wang, Chen, Zhuang, Lee,
  Huang, Yu, CuiZhu, Ming, Yao, Gokturk, Pfister, and Lee]{xia2026rrsi}
Peng Xia, Rujun Han, Zifeng Wang, Yanfei Chen, Yufan Zhuang, Yoonho Lee,
  Chengsong Huang, Han Yu, Zhongying CuiZhu, Yifei Ming, Huaxiu Yao, Burak
  Gokturk, Tomas Pfister, and Chen-Yu Lee.
\newblock {RRSI}: Regularized recursive self-improvement of agent harnesses.
\newblock \emph{arXiv preprint arXiv:2609.24972}, 2026{\natexlab{b}}.

\bibitem[Xiang et~al.(2026)Xiang, Chen, Xu, Wang, Lv, Deng, Zhu, Dong, Zhao,
  Yuan, et~al.]{xiang2026native}
Jianfeng Xiang, Xiaoxue Chen, Sicheng Xu, Ruicheng Wang, Zelong Lv, Yu~Deng,
  Hongyuan Zhu, Yue Dong, Hao Zhao, Nicholas~Jing Yuan, et~al.
\newblock Native and compact structured latents for 3d generation.
\newblock In \emph{Proceedings of the IEEE/CVF Conference on Computer Vision
  and Pattern Recognition}, pp.\  14419--14429, 2026.

\bibitem[Xiao et~al.(2026)Xiao, Ye, Hao, Yang, Xie, and Yi]{xiao2026beyond}
Zijian Xiao, Zipeng Ye, Jinkun Hao, Xiong Yang, Yuchen Xie, and Ran Yi.
\newblock Beyond placement and articulation: Usage-driven code scenes for
  embodied interaction.
\newblock \emph{arXiv preprint arXiv:2608.18840}, 2026.

\bibitem[Xu et~al.(2026)Xu, Li, Lin, Xue, Xian, Xu, Wu, Zhang, Deng, Yu,
  et~al.]{xu2026deepseek}
Anyi Xu, B~Li, Bangcai Lin, Bing Xue, BingCheng Xian, Bingzheng Xu, Bochao Wu,
  Bowei Zhang, Boyi Deng, CC~Yu, et~al.
\newblock Deepseek-v4. 1-flash: Pushing the limits of kv cache compression.
\newblock \emph{arXiv preprint arXiv:2609.19969}, 2026.

\bibitem[Yang et~al.(2026{\natexlab{a}})Yang, Jia, Zhang, and
  Huang]{yang2026sceneweaver}
Yandan Yang, Baoxiong Jia, Shujie Zhang, and Siyuan Huang.
\newblock Sceneweaver: All-in-one 3d scene synthesis with an extensible and
  self-reflective agent.
\newblock \emph{Advances in neural information processing systems},
  38:\penalty0 140319--140351, 2026{\natexlab{a}}.

\bibitem[Yang et~al.(2026{\natexlab{b}})Yang, Luo, Gan, Hao, Lu, Yan, Lyu, and
  Xu]{yang2026code}
Yixuan Yang, Zhen Luo, Wanshui Gan, Jinkun Hao, Junru Lu, Jinghao Yan, Zhaoyang
  Lyu, and Xudong Xu.
\newblock Code-as-room: Generating 3d rooms from top-down view images via
  agentic code synthesis.
\newblock \emph{arXiv preprint arXiv:2605.18451}, 2026{\natexlab{b}}.

\bibitem[Yang et~al.(2024)Yang, Sun, Weihs, VanderBilt, Herrasti, Han, Wu,
  Haber, Krishna, Liu, et~al.]{yang2024holodeck}
Yue Yang, Fan-Yun Sun, Luca Weihs, Eli VanderBilt, Alvaro Herrasti, Winson Han,
  Jiajun Wu, Nick Haber, Ranjay Krishna, Lingjie Liu, et~al.
\newblock Holodeck: Language guided generation of 3d embodied ai environments.
\newblock In \emph{2024 IEEE/CVF Conference on Computer Vision and Pattern
  Recognition (CVPR)}, pp.\  16277--16287. IEEE, 2024.

\bibitem[Yang et~al.(2026{\natexlab{c}})Yang, Guo, Huang, Zou, Yu, Li, Cao, and
  Liu]{yang2026holopart}
Yunhan Yang, Yuanchen Guo, Yukun Huang, Zi-Xin Zou, Zhipeng Yu, Yangguang Li,
  Yanpei Cao, and Xihui Liu.
\newblock Holopart: Generative 3d part amodal segmentation.
\newblock In \emph{International Conference on Learning Representations},
  volume 2026, pp.\  52657--52678, 2026{\natexlab{c}}.

\bibitem[Yu et~al.(2026)Yu, Wu, Yin, Chen, Zhao, Wang, Yan, and
  Yang]{yu2026recursive}
Zhaochen Yu, Yingcheng Wu, Zhenfei Yin, Kaiyuan Chen, Zhe Zhao, Mengdi Wang,
  Shuicheng Yan, and Ling Yang.
\newblock Recursive experiential-working memory evolution for long-horizon
  agent harnesses.
\newblock \emph{arXiv preprint arXiv:2608.24876}, 2026.

\bibitem[Zala et~al.(2024)Zala, Cho, Lin, Yoon, and Bansal]{zala2024envgen}
Abhay Zala, Jaemin Cho, Han Lin, Jaehong Yoon, and Mohit Bansal.
\newblock Envgen: Generating and adapting environments via llms for training
  embodied agents.
\newblock \emph{arXiv preprint arXiv:2403.12014}, 2024.

\bibitem[Zheng et~al.(2026)Zheng, Wu, Zhang, He, Zhang, Coleman, Wei, Bai, Liu,
  Liu, et~al.]{zheng2026dream}
Tong Zheng, Xidong Wu, Zheng Zhang, Zhankui He, Chaoyi Zhang, Benjamin Coleman,
  Ruoqiao Wei, Di~Bai, Haolin Liu, Rui Liu, et~al.
\newblock Dream-rsi: Recursive self-improvement through evolving worlds.
\newblock \emph{arXiv preprint arXiv:2609.14858}, 2026.

\bibitem[Zhou et~al.(2026)Zhou, Li, Lyu, Song, Huang, Zheng, Rupprecht,
  Vedaldi, and Wu]{zhou2026articraft}
Matt Zhou, Ruining Li, Xiaoyang Lyu, Zhaomou Song, Zhening Huang, Chuanxia
  Zheng, Christian Rupprecht, Andrea Vedaldi, and Shangzhe Wu.
\newblock Articraft: An agentic system for scalable articulated 3d asset
  generation.
\newblock \emph{arXiv preprint arXiv:2605.15187}, 2026.

\end{thebibliography}
\end{document}